\documentclass{article}
\usepackage{iclr2027_conference,times}

\newif\ificlrpreprint
\iclrpreprinttrue
\ificlrpreprint
  \iclrfinalcopy
\fi

\usepackage[utf8]{inputenc}
\usepackage[T1]{fontenc}
\usepackage{amsmath,amssymb,mathtools,bm}
\usepackage{booktabs}
\usepackage{nicefrac}
\usepackage{microtype}
\usepackage{xcolor}
\usepackage{graphicx}
\usepackage{subcaption}
\usepackage{wrapfig}
\usepackage{placeins}
\usepackage{algorithm}
\usepackage{enumitem}
\usepackage[noend]{algpseudocode}
\usepackage{pgfplots}
\pgfplotsset{compat=1.17} 
\usepackage{hyperref}
\usepackage{url}
\usepackage{etoolbox}
\newcommand{\eqfontsize}{\edef\eqsavedbls{\the\baselineskip}\footnotesize\baselineskip=\eqsavedbls\relax}
\AtBeginEnvironment{equation}{\eqfontsize}
\AtBeginEnvironment{equation*}{\eqfontsize}
\hypersetup{pdfauthor={},pdftitle={Can Test-Time Training Learn from Failures Alone?}}

\newcommand{\methodname}{\textsc{CoRed}}
\newcommand{\countdown}{\textsc{Countdown}}

\title{Can Language Models Learn from Failures Alone at Test Time?}
\ificlrpreprint
  \author{%
    Songtao Wang$^{\mathcal{A}}$ \enspace
    Quang Hieu Pham$^{\mathcal{A}}$ \enspace
    \textbf{Xi Ye}$^{\mathcal{A}\mathcal{M}}$\\[6pt]
    $^{\mathcal{A}}$University of Alberta \quad
    $^{\mathcal{M}}$Alberta Machine Intelligence Institute (Amii)\\[2pt]
    \texttt{\{songtao2, quanghieupham, xi.ye\}@ualberta.ca}%
  }
\else
  \author{}
\fi
\hypersetup{pdftitle={Can Language Models Learn from Failures Alone at Test Time?}}

\begin{document}
\maketitle
\ificlrpreprint
  \lhead{Can Language Models Learn from Failures Alone at Test Time?}
\fi

\begin{abstract}


Test-time training (TTT), where language models (LMs) undergo parameter updates during inference, has emerged as a promising approach for adapting LMs to individual problems. Prior work on problem-specific TTT often operates in hill-climbing settings, where candidate solutions can be evaluated with a fine-grained scalar reward. This paper asks: how far can test-time training go when learning only from failures, without such fine-grained feedback? We adapt a range of existing optimization methods to this regime and propose \emph{Controlled Redistribution (\methodname{})}, which treats failure-only TTT as controlled reshaping of the model's token-level predictive distribution. Across countdown games, math, and code tasks, \methodname{} improves both solvability and sample efficiency. On challenging math problems, \methodname{} enables Qwen3-4B-Instruct to solve more than $2\times$ as many problems as the frozen base model within 4,096 attempts, while substantially reducing the number of attempts required to reach the first correct solution on problems that the base model can eventually solve within 4,096 attempts. Our results demonstrate that substantial test-time adaptation is possible even when learning from failures alone. Code is available at \url{https://github.com/songtao-x/ttt_failure}\looseness=-1

\end{abstract}

\section{Introduction}
\label{sec:introduction}

Modern inference paradigms increasingly trade additional computation for deeper problem solving, allowing models to search, refine, and adapt their reasoning on challenging individual instances \citep{self-consistency,tree-of-thoughts, test-time-scaling}. Test-time training (TTT) takes this idea further by using inference-time compute not only to generate more samples, but also to update the model: the model repeatedly generates candidate solutions, evaluates them, and performs parameter updates on the same problem instance \citep{ttt-discover, akyurek2025ttt}.

\begin{wrapfigure}{r}{0.5\textwidth}
  \centering
  \vspace{-1em}
  \includegraphics[width=\linewidth]{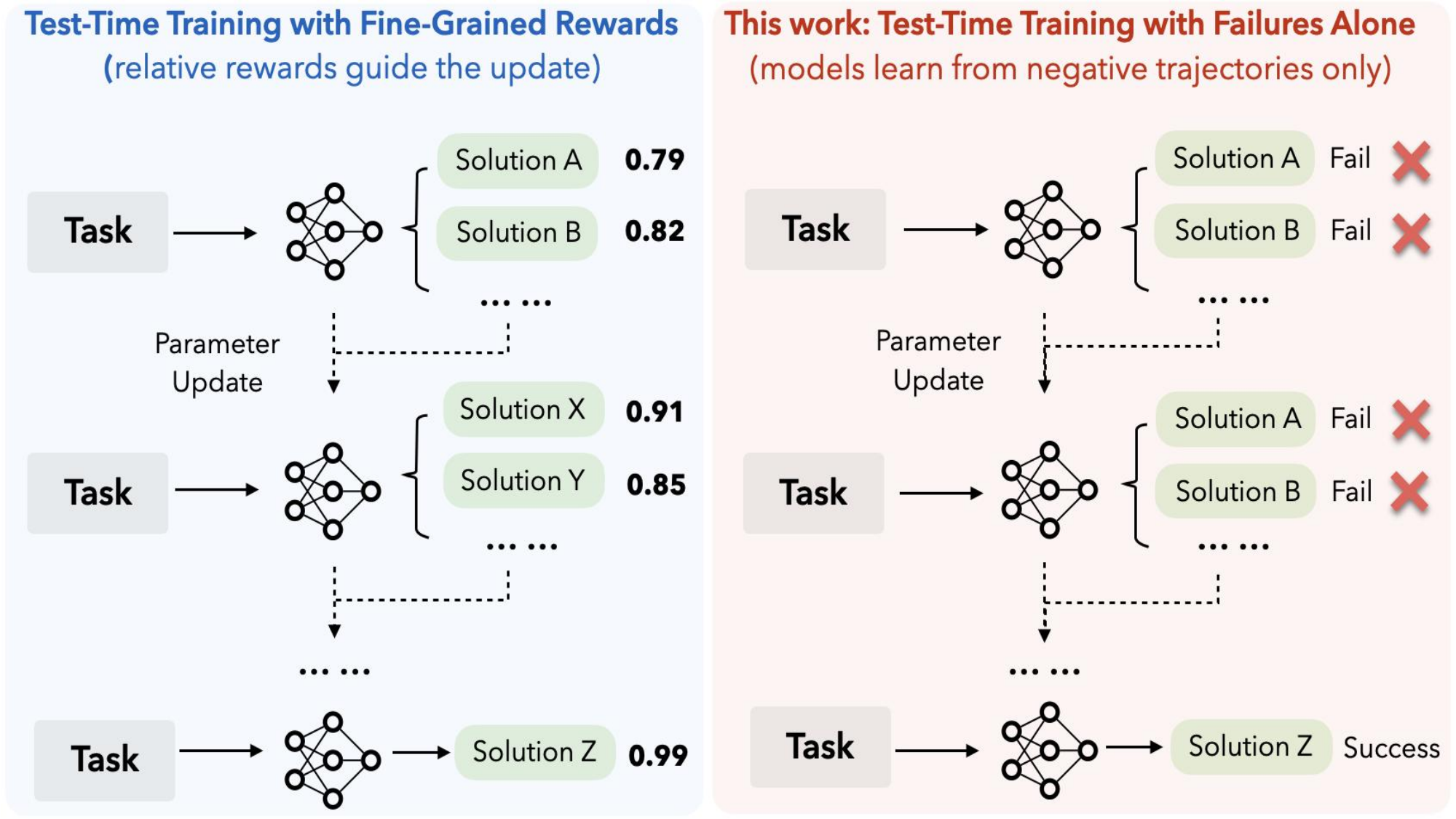}
  \caption{Illustration of the test-time training setting studied in this paper, where the model is iteratively updated using only failed trajectories, without access to a fine-grained scalar reward.}
  \vspace{-1.5em}
  \label{fig:ttt_figure}
\end{wrapfigure}



Existing TTT applications typically operate in settings with fine-grained scalar feedback, such as continuous objectives measuring solution quality (e.g., runtime in GPU kernel engineering~\citep{ttt-discover}). As illustrated in Figure~\ref{fig:ttt_figure} (left), such feedback turns adaptation into a hill-climbing problem: even when all candidates fail, relative scores indicate which solutions are better. \textbf{We instead study a substantially different regime} as in Figure~\ref{fig:ttt_figure} (right), in which the model receives only failed trajectories, with no score or ranking among them. Before the first success, every candidate is simply rejected, providing no direct evidence about which behaviors should be reinforced or which failures are closer to success.

We take a first step toward studying whether TTT can still provide meaningful gains in this failure-only regime. We adapt a range of existing techniques, such as Unlikelihood Training~\citep{ult} and Self-Distillation Policy Optimization~\citep{sdpo}, and evaluate how effectively they can exploit all-negative trajectories. We further propose \textbf{Controlled Redistribution (\methodname{})}, a framework designed specifically for failure-only TTT that views test-time adaptation as controlled reshaping of the model's token-level predictive distribution. \methodname{} decreases the probability of token choices appearing in failed trajectories, balances this negative pressure across sampled tokens with a reshaped unlikelihood learning objective, and uses a fixed base-policy KL constraint to control how probability mass is redistributed. Together, these components enable targeted exploration away from failed trajectories without drifting arbitrarily from the base policy.

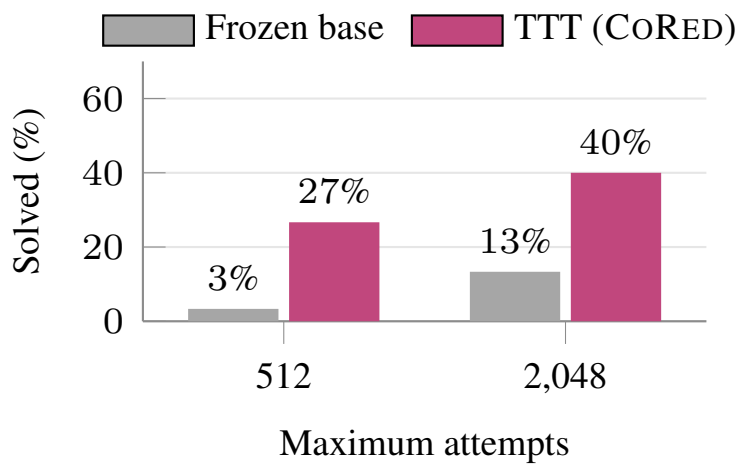
\begin{wrapfigure}{r}{0.38\textwidth}
  \centering
  \vspace{-1em}
\begin{tikzpicture}
\definecolor{cored}{HTML}{C1477D}
\definecolor{frozen}{HTML}{A6A6A6}
\begin{axis}[
    width=\linewidth,
    height=3.3cm,
    ybar=2pt,
    bar width=17pt,
    area legend,
    ymin=0, ymax=70,
    ytick={0,20,40,60},
    ylabel={Solved (\%)},
    xlabel={Maximum attempts},
    xtick={0,1},
    xticklabels={512,{2,048}},
    enlarge x limits=0.5,
    axis x line*=bottom,
    axis y line*=left,
    axis line style={black!45},
    tick style={black!45},
    ymajorgrids=true,
    grid style={black!10},
    tick label style={font=\scriptsize},
    label style={font=\scriptsize},
    legend style={
        at={(0.5,1.01)}, anchor=south,
        draw=none, font=\scriptsize,
        inner sep=0pt,
        legend columns=2, /tikz/every even column/.append style={column sep=3pt}
    },
    nodes near coords={\pgfmathprintnumber[fixed,precision=0]{\pgfplotspointmeta}\%},
    every node near coord/.append style={font=\scriptsize, text=black},
]
\addplot[fill=frozen, draw=none] coordinates {(0,3.333333) (1,13.333333)};
\addplot[fill=cored, draw=none] coordinates {(0,26.666667) (1,40)};
\legend{Frozen base,TTT (\methodname{})}
\end{axis}
\end{tikzpicture}
  \vspace{-1em}
  \caption{Solve rates of Qwen3-4B-Instruct on hard math problems at matched attempt budgets.}
  \label{fig:intro-success}
  \vspace{-1em}
\end{wrapfigure}

We evaluate and consider failure-only TTT successful by asking whether it can 1) solve problems that the frozen base model rarely solves even after extensive sampling, and 2) reduce the number of attempts needed to find a first successful solution. These gains are particularly  useful when verification is costly. Candidate solutions may require expensive execution-based evaluation, while more open-ended problems may depend on expert judgment for reliable verification. In such settings, reducing the number of failed attempts reduces the amount of verification required. Figure~\ref{fig:intro-success} illustrates this behavior: TTT solves more problems than repeated sampling from the frozen base model under the same attempt budget.

We evaluate on hard countdown, math, and coding tasks against frozen-model sampling and baselines adapted from unlikelihood training, negative sample reinforcement, entropy minimization, and self-distillation policy optimization~\citep{ult,nsr,entropymin,sdpo}. \methodname{} improves both solvability and sample efficiency across settings. On hard math problems, Qwen3-4B-Instruct~\citep{Yang2025Qwen3TR} reaches a 46.7\% solve rate within 4,096 attempts, compared with 20.0\% for naive sampling. On hard Codeforces problems, the frozen model solves only 6.7\% within 4,096 attempts, while \methodname{} solves 16.7\% using around 800 attempts per problem. Analysis on Countdown further shows that failure-only adaptation meaningfully reshapes subsequent exploration.
Overall, our results highlight the promise of TTT even without dense, scalar rewards. 

Our contributions are: 1) We take the first step toward studying failure-only TTT and adapt existing methods to this setting. 2) We propose \methodname{}, which performs controlled redistribution of probability mass from failed rollouts. 3) We empirically show that \methodname{} improves both solve rate and sample efficiency on hard problems under failure-only TTT.

\section{Problem Setup: Test-Time Training from Failures Alone}
\label{sec:preliminary}

\subsection{Preliminaries: Test-Time Training}
\label{sec:general-ttt}
We first set up the preliminaries for general test-time training (TTT). We focus on \emph{instance-specific TTT},
which adapts a pretrained reference policy $\pi_0$ to a single test problem $x$. TTT initializes temporary adaptation parameters $\phi_0$ such that $\pi_{\phi_0}=\pi_0$. 
At iteration $s$, the autoregressive policy generates a batch of candidate solutions $\mathcal{B}_s=\{y_{s,k}\}_{k=1}^{K}$, where $y_{s,k}\sim\pi_{\phi_s}(\cdot\mid x)$.



A problem-specific evaluator $F_x$ provides the feedback dataset at iteration s:
\[
\mathcal D_s
=
\{(y_{s,k},F_x(y_{s,k}))\}_{k=1}^{K}.
\]

Based on the observed feedback, the policy is updated according to a generic update-rule $\mathcal{U}$:
\begin{equation}
\phi_{s+1}
=
\mathcal{U}
\left(
\phi_s;
\mathcal{D}_s,
\pi_0
\right),
\label{eq:general-ttt-update}
\end{equation}

\textbf{Prominent Applications of TTT with a Fine-Grained Scalar Reward.}
Recent applications of TTT include mathematical discovery, kernel engineering, and algorithm optimization, where fine-grained scalar rewards distinguish candidate quality~\citep{ttt-discover,math-discovery,kernelbot,erdos}.

Given the feedback dataset $\mathcal D_s$, a batch-centered
policy-gradient update is
\begin{equation}
\label{eq:reward-objective}
\mathcal U(\phi_s;\mathcal D_s,\pi_0)
=
\phi_s+\frac{\eta}{K}\sum_{k=1}^{K}
\bigl(F_x(y_{s,k})-\bar F_s\bigr)
\nabla_{\phi_s}\log\pi_{\phi_s}(y_{s,k}\mid x),
\end{equation}
where $\bar F_s=K^{-1}\sum_{k=1}^{K}F_x(y_{s,k})$
and $\eta>0$ is the learning rate.
When all batch rewards are identical, the centered
gradient estimate is zero.

Hence, a fine-grained scalar reward provides a contrastive optimization signal among candidates, and existing methods rely on variation in $F_x(y)$ to distinguish better from worse candidates.




\subsection{Test-Time Training from Failures Alone}
We then specialize the TTT framework to a stricter regime, failure-alone TTT, where feedback is restricted to a binary verifier $F_x(y)\in\{0,1\}$ indicating rejection or acceptance, respectively.
The procedure terminates upon finding an accepted candidate and returns a verified solution. Thus, every update uses an all-negative batch:
\begin{equation}
\mathcal{B}_s^{-}=\{y_{s,k}\}_{k=1}^{K},
\qquad
F_x(y)=0
\quad\text{for all }y\in\mathcal{B}_s^{-}.
\label{eq:all-negative-batch}
\end{equation}

These batches before the first success provide no reward-based ranking among candidates:
$F_x(y_{s,k})=\bar F_s=0$ for every $k$.
Consequently, the centered gradient estimate in
Eq.~\ref{eq:reward-objective} vanishes, leaving the policy unchanged.
The challenge is therefore to extract useful adaptation signals
from rejection alone, without successful trajectories or
fine-grained rewards.

\textbf{Evaluation protocol.} Our objective is to reduce the number of attempts required to reach the first
success. We order all evaluated rollouts as $y_1,y_2,\ldots$ and define the
first-success time \begin{equation}
T^\star(x)
=
\inf
\left\{
n\geq 1:
F_x(y_n)=1
\right\},
\label{eq:first-success-time}
\end{equation}
with $T^\star(x)=\infty$ if no verified solution is found. In other words, we aim at improving sample efficiency by reducing $T^\star(x)$, represented as required sample attempts before the first success.




\subsection{Existing Methods under Failure-Only Feedback}
\label{sec:failure-baselines}
While TTT from failure only has been under-explored in the literature, we instantiate several existing technique under the failure-only setting. These adapted techniques differ in how they convert rejected rollouts into a parameter update. We show the objective functions $\mathcal{L}$ that allow them to learn from negative rollouts.
For the following objectives, we write $y_i=y_{s,i}$ and define
$p_{i,t}^{\phi}(v)=\pi_\phi(v\mid x,y_{i,<t})$ and
$p_{i,t}^{\phi}=p_{i,t}^{\phi}(y_{i,t})$;
$\langle\cdot\rangle_{\mathcal{B}_s^{-}}$ denotes the uniform
average over all token positions in $\mathcal{B}_s^{-}$.

\textbf{Naive Sampling.}
The simplest approach performs no adaptation and repeatedly samples from the frozen reference policy $\pi_0$. I.e., $y_n \sim \pi_0(\cdot\mid x),\,\, n=1,\ldots,N$.

\textbf{Unlikelihood Training (UL)}~\citep{ult} applies token-level unlikelihood loss to a rejected rollout:
\begin{equation*}
\mathcal{L}_{\mathrm{UL}}
\left(
\phi;\mathcal{B}_s^{-}
\right)
=
\left\langle
-\log
\left(
1-p_{i,t}^{\phi}
\right)
\right\rangle_{\mathcal{B}_s^{-}}.
\end{equation*}
Minimizing this objective decreases the probability of each token sampled along a failed trajectory.

\textbf{Negative Sample Reinforcement (NSR)}~\citep{nsr} assigns reward $-1$ to each
rejected rollout. Following its token-level gradient analysis, the objective is given as:
\begin{equation*}
\mathcal{L}_{\mathrm{NSR}}
\left(\phi;\mathcal{B}_s^{-}\right)
=
\left\langle
p_{i,t}^{\phi}
\right\rangle_{\mathcal{B}_s^{-}}.
\end{equation*}

\textbf{Entropy Minimization (EM)}~\citep{entropymin} sharpens the model's predictive distribution at prefixes encountered in the sampled rollouts. Define
$H_{i,t}^{\phi}
=
-
\sum_{v\in\mathcal{V}}
p_{i,t}^{\phi}(v)
\log p_{i,t}^{\phi}(v)$,
where $\mathcal{V}$ is the vocabulary. We adapt the objective to the
failure-only protocol by minimizing entropy on prefixes from the rejected batch:
\begin{equation*}
\mathcal{L}_{\mathrm{EM}}
\left(
\phi;\mathcal{B}_s^{-}
\right)
=
\left\langle
H_{i,t}^{\phi}
\right\rangle_{\mathcal{B}_s^{-}}.
\end{equation*}

\textbf{Self-distillation Policy Optimization (SDPO)}~\citep{sdpo} trains an
unconditioned policy to match a stop-gradient teacher policy conditioned on
feedback. The original method assumes that feedback can be represented as
text and may contain detailed environment information. To instantiate SDPO
under failure-only feedback, let $f_i^{-}$ denote a textual hint of the binary verifier result associated with $y_i$ (i.e., a feedback that a solution is incorrect). Define the feedback-conditioned teacher distribution
\begin{equation*}
q_{i,t}^{\phi}(v)
=
\pi_{\phi}
\left(
v\mid x,f_i^{-},y_{i,<t}
\right).
\end{equation*}
The SDPO objective minimizes the KL between the feedback-conditioned teacher and student.
\begin{equation*}
\mathcal{L}_{\mathrm{SDPO}}
\left(
\phi;\mathcal{B}_s^{-}
\right)
=
\left\langle
\operatorname{KL}
\left(
p_{i,t}^{\phi}(\cdot)
\;\middle\|\;
\operatorname{stopgrad}
\left[
q_{i,t}^{\phi}(\cdot)
\right]
\right)
\right\rangle_{\mathcal{B}_s^{-}}.
\end{equation*}




\section{Method: Controlled Redistribution}
\label{sec:method}

With only failure feedback, a natural strategy is to \emph{unlearn} rejected trajectories by decreasing their probability. We propose Controlled Redistribution (\methodname{}), which follows this principle while adapting unlikelihood training (UL) to better suit failure-only TTT. At a high level, we consider two factors in effectively redistributing probability mass under failure-only supervision: (1) how strongly sampled tokens should be suppressed as a function of their current probability, and (2) how the removed probability mass should be redistributed in the absence of any positive supervision. We first examine a limitation of vanilla UL in this setting, which motivates our two proposed components: a smoothed unlikelihood objective (\S~\ref{sec:smo}) and a fixed base-policy KL constraint (\S~\ref{sec:base-policy-kl}).

\textbf{Limitations of Unlikelihood Training.} We begin by analyzing why updates of vanilla \textsc{UL} can be undesirable for failure-only TTT, particularly on reasoning-intensive tasks. The key issue is that \textbf{UL applies stronger negative pressure to sampled tokens that the model currently assigns higher probability}. In a rejected reasoning trajectory, however, many such high-confidence tokens may correspond to locally correct computations, common syntax, or otherwise reliable steps rather than the source of the final failure.

Specifically, let $p_j=\operatorname{softmax}(z)_j$ denote the probability of token $j$ at a sampled context. For a sampled token $y$, the unlikelihood loss $\ell_{\mathrm{UL}}(p_y)=-\log(1-p_y)$
has sampled-token logit gradient
\begin{equation}
\frac{\partial \ell_{\mathrm{UL}}}{\partial z_y}=p_y.
\label{eq}
\end{equation}
Thus, the sampled-token logit is suppressed in proportion to the token's probability.

\begin{figure}[!t]
  \centering
  \vspace{-1em}
  \includegraphics[width=0.9\textwidth, trim = 0 50 0 0 crop]{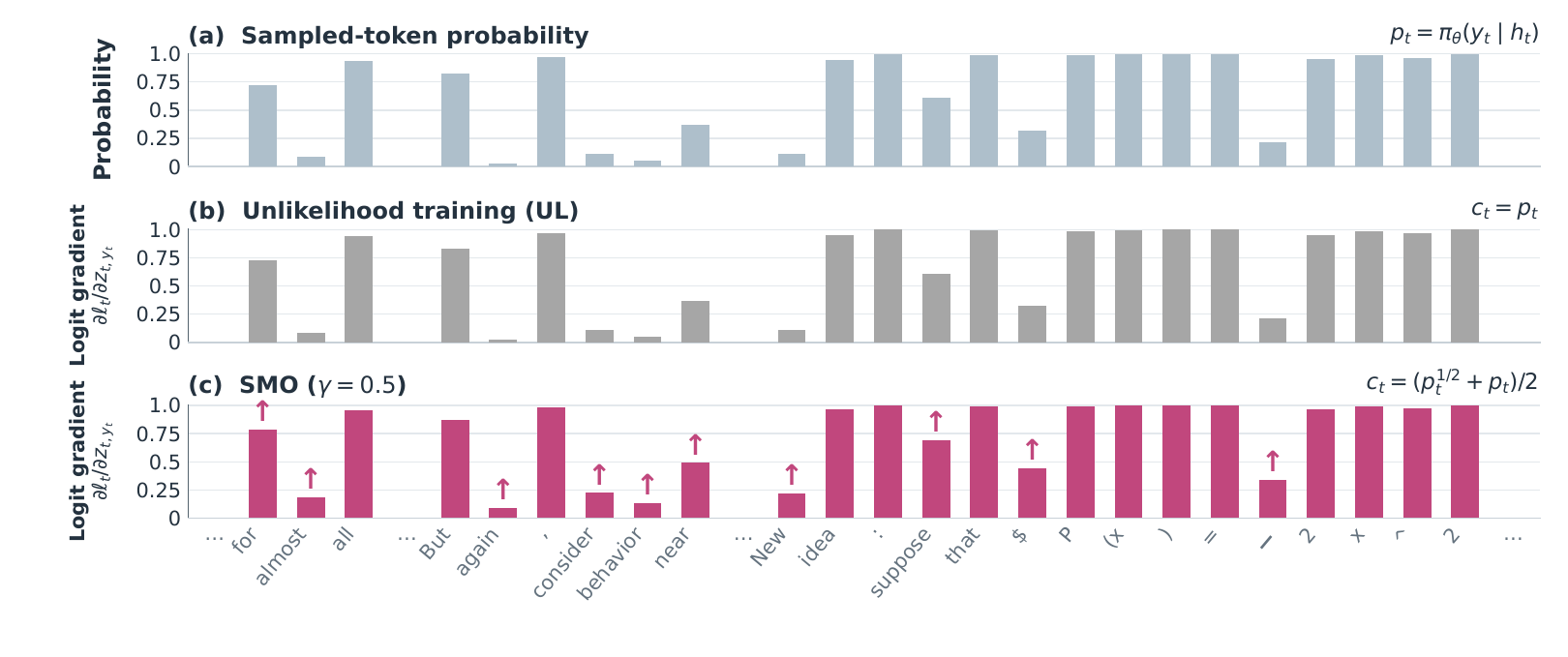}
  \caption{Illustration of sampled-token probabilities and gradients with respect to sampled-token logits in a rejected reasoning trajectory. UL predominantly penalizes high-confidence tokens, even when they represent locally correct computations, while placing little negative pressure on lower-probability choices. SMO better balances this pressure by upweighting lower-probability tokens.}
  \label{fig:smo_figure}
  \vspace{-1em}
\end{figure}

This behavior is potentially problematic when supervision is available only at the trajectory level. Reasoning traces often contain many highly predictable tokens that are locally correct despite appearing in an ultimately incorrect solution. In math problems, these may include routine equations and calculations. For example, Figure~\ref{fig:smo_figure} shows intermediate mathematical tokens such as $P(x)=-2x^2$ whose probabilities approach $1$. Similarly, in coding problems, syntax  and repeated structural patterns can be assigned very high probability. Vanilla \textsc{UL} therefore concentrates a substantial fraction of its negative pressure on these confident tokens, even though they may not be responsible for the failure. Meanwhile, lower-probability tokens---which often occur at more uncertain decision points where alternative reasoning branches are possible~\citep{beyond80}---receive weak updates. 

\subsection{Reshaping Unlikelihood Objective}
\label{sec:smo}

The limitations of vanilla \textsc{UL} motivate modifying how negative pressure depends on the probability of a sampled token. Our first control therefore reshapes this dependence to place relatively greater pressure on low-probability sampled tokens. To achieve this, we introduce the \textbf{smoothed unlikelihood objective} (SMO):
\begin{equation}
\ell_{\mathrm{SMO}}(p_y;\gamma)
=
-\log(1-p_y^\gamma),
\qquad 0<\gamma\leq1,
\label{eq:smo}
\end{equation}
which recovers vanilla UL when $\gamma=1$. For the sampled-token logit $z_y$, the gradient is
\begin{equation}
\frac{\partial \ell_{\mathrm{SMO}}}{\partial z_y}
=
c_\gamma(p_y)
=
\frac{\gamma p_y^\gamma(1-p_y)}
{1-p_y^\gamma}.
\label{eq:smo-grad}
\end{equation}
\vspace{-1em}

For $0<\gamma<1$, $c_\gamma(p_y)$ is larger than the corresponding UL gradient $p_y$ for $p_y\in(0,1)$, while approaching the same limit as $p_y\to1$. Importantly, the amplification is concentrated on low-probability sampled tokens and diminishes as $p_y$ increases. As illustrated in Figure~\ref{fig:smo_figure}, SMO substantially upweights  lower-probability sampled choices. Thus, SMO redistributes update strength toward less confident decisions rather than concentrating penalties on confident, locally correct tokens.

\begin{wrapfigure}{r}{0.38\textwidth}
\vspace{-1em}
  \centering
\begin{tikzpicture}
\definecolor{smopink}{HTML}{C1477D}
\definecolor{ulgray}{HTML}{999999}
\begin{axis}[
    width=\linewidth,
    height=3.5cm,
    xmode=log,
    xmin=0.001, xmax=1,
    ymin=0, ymax=17.5,
    xtick={0.001,0.01,0.1,1},
    ytick={1,5,10,15},
    xlabel={Token probability $p_y$},
    ylabel={Gradient ratio},
    axis x line*=bottom,
    axis y line*=left,
    axis line style={black!45},
    tick style={black!45},
    tick label style={font=\scriptsize},
    label style={font=\scriptsize},
    ymajorgrids=true,
    grid style={black!10},
    legend style={
        at={(0.5,1.03)}, anchor=south,
        draw=none, font=\scriptsize, inner sep=0pt,
        legend columns=2,
        /tikz/every even column/.append style={column sep=4pt}
    },
]
\addplot[ulgray, thick, dashed, domain=0.001:1, samples=2] {1};
\addplot[smopink, thick, domain=-3:0, samples=201, variable=\t]
    ({10^\t},{(1+10^(-\t/2))/2});
\legend{$1\times$ reference,SMO}
\addplot[only marks, mark=*, mark size=1.5pt, smopink, forget plot]
    coordinates {(0.01,5.5)};
\node[anchor=west, font=\scriptsize, inner sep=1pt]
    at (axis cs:0.016,8.5) {$5.5\times$};
\draw[->, black!55, thin] (axis cs:0.018,7.4) -- (axis cs:0.0105,5.8);
\end{axis}
\end{tikzpicture}
  \captionsetup{skip=3pt}
  \caption{SMO-to-UL gradient ratio for $\gamma=0.5$.}
  \label{fig:smo-strength}
  \vspace{-2em}
\end{wrapfigure}
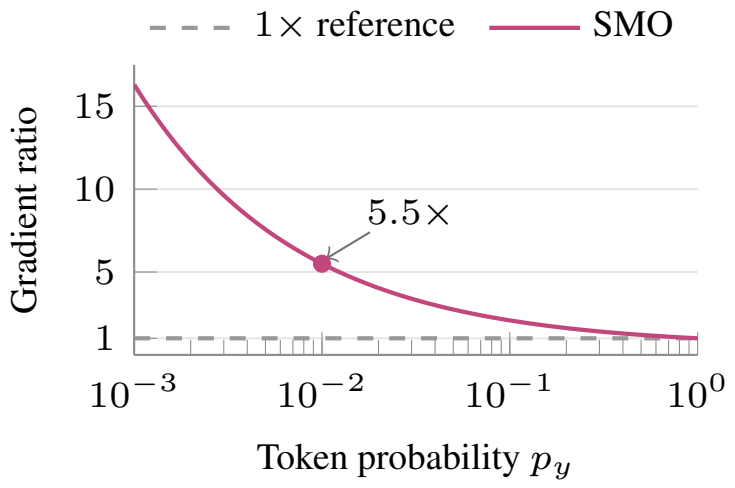

For a concrete example, when $\gamma=\tfrac12$, the sampled-token logit gradient and its ratio to the UL gradient simplify to
\begin{equation*}
c_{1/2}(p_y)
=
\frac{p_y^{1/2}+p_y}{2},
\qquad
\frac{c_{1/2}(p_y)}{p_y}
=
\frac{1+p_y^{-1/2}}{2}.
\end{equation*}

Figure~\ref{fig:smo-strength} visualizes this ratio as a function of token probability on a logarithmic axis. At $p_y=10^{-2}$, SMO produces a gradient $5.5\times$ that of UL, whereas at $p_y=0.99$, the ratio is only approximately $1.003$. Thus, SMO selectively amplifies updates on low-probability sampled choices while preserving nearly the same pressure as UL on highly confident tokens. This yields a more balanced distribution of negative pressure across tokens with different confidence levels. \textbf{We set $\gamma$ to be 0.5 throughout our experiments.}

Let $\mathcal B_s^{-}$ denote the batch of rejected trajectories at test-time step $s$, $N_i$ the number of generated tokens in trajectory $i$, and $h_{i,t}=(x,y_{i,<t})$ the context at position $t$. We apply SMO to every sampled token in each rejected trajectory, resulting in the batch-level objective
\begin{equation}
\mathcal L_{\mathrm{SMO}}
=
\frac{1}{|\mathcal B_s^{-}|}
\sum_{i=1}^{|\mathcal B_s^-|}\
\frac{1}{N_i}
\sum_{t=1}^{N_i}
\ell_{\mathrm{SMO}}\!\left(
\pi_{\phi_s}(y_{i,t}\mid h_{i,t});\gamma
\right).
\label{eq:smo-batch}
\end{equation}

\textbf{Alternative Reshaping via Entropy Gating. }
\label{sec:method-gated}
While SMO provides a smooth and general mechanism for reshaping negative pressure across token probabilities, controlled redistribution can also be implemented more aggressively by explicitly preventing updates to highly confident tokens.

Recent work suggests that high-entropy tokens often mark branching or planning decisions, while low-entropy tokens tend to reflect deterministic execution steps~\citep{beyond80, emergent_rl}. This motivates an alternative \textbf{entropy-gated} variant. We apply the negative objective only at the $20\%$ of sampled positions with the highest entropy and mask its gradients elsewhere. This avoids directly penalizing masked tokens in routine arithmetic or other locally deterministic computations.

We find SMO to work well generally across settings, while entropy gating can be particularly effective when the token distribution is highly skewed and trajectories contain a large fraction of near-deterministic, high-confidence tokens. See \S~\ref{sec:abalation} for further analysis.

\subsection{Base-Policy KL Constraint}
\label{sec:base-policy-kl}
Failure-only feedback provides no guidance on which alternatives are preferable, so repeated on-policy updates can cause the adapted policy to drift toward poorly supported regions.
To limit this drift, we use a KL constraint to keep the adapted policy close to the fixed base policy $\pi_0$ at the sampled contexts. For each position, let $p_{i,t}^{\phi_s}(v)=\pi_{\phi_s}(v\mid h_{i,t})$ and $p_{i,t}^{0}(v)
=
\pi_{\phi_0}(v\mid h_{i,t})$ denote the adapted and base-policy distributions, respectively. We define the base-policy KL constraint

\begin{equation}
\mathcal L_{\mathrm{KL}}
=
\left\langle
D_{\mathrm{KL}}\left(
p_{i,t}^{\phi_s}(\cdot)
\;\middle\|\;
p_{i,t}^{0}(\cdot)
\right)
\right\rangle_{\mathcal B_s^-}^{\mathrm{traj}},
\label{eq:base-kl}
\end{equation}
where $\langle\cdot\rangle_{\mathcal B_s^-}^{\mathrm{traj}}$
averages over tokens within each trajectory, then over
rejected trajectories, as in Eq.~\eqref{eq:smo-batch}.
We optimize the complete objective:
\begin{equation}
\mathcal{L}_{\mathrm{CoRed}}
=
\mathcal{L}_{\mathrm{SMO}}
+
\beta_{\mathrm{KL}}\mathcal{L}_{\mathrm{KL}},
\label{eq:smo-with-kl}
\end{equation}
where $\beta_{\mathrm{KL}}\geq 0$ controls the strength of the KL regularizer.
In all experiments, \textbf{\methodname{} (ours)} refers to
this combined SMO + KL objective. The reference distribution is computed with the adaptation parameters disabled and remains fixed throughout TTT.

\section{Experiments}
\label{sec:exp}
We conduct experiments to investigate the effectiveness of test-time training under failure-only feedback. We benchmark several existing optimization methods adapted to this setting and compare them with our proposed \methodname{} method.

Our experiments cover two model families, Qwen3-4B-Instruct~\citep{Yang2025Qwen3TR} and Llama-3.2-3B-Instruct~\citep{dubey2024llama}, across three reasoning-intensive domains. We begin with \emph{Countdown}, a controlled arithmetic reasoning task whose trajectories can be readily analyzed to study the dynamics of failure-only TTT (\S\ref{sec:exp_countdown}). We then evaluate on substantially harder mathematical reasoning (\S\ref{exp:math}) and competitive programming problems (\S\ref{exp:code}).

\textbf{Methods.}
We evaluate multiple methods adapted for failure-only TTT as introduced in \S\ref{sec:failure-baselines}, including Naive Sampling, Unlikelihood Training (\textbf{UL})~\citep{ult}, Negative Sample Reinforcement (\textbf{NSR})~\citep{nsr}, Entropy Minimization (\textbf{EM})~\citep{entropymin}, and Self-Distillation Policy Optimization (\textbf{SDPO})~\citep{sdpo}. We refer to our approach as \textbf{\methodname{}}. Appendix~\ref{sec:appendix:implementation} includes more implementation details and hyper-parameters of our approach and baselines.

\textbf{Evaluation and Research Questions.}
We evaluate failure-only TTT along two dimensions: \emph{solvability} and \emph{sample efficiency}. First, we ask \emph{whether TTT can solve problems that remain unsolved by naive sampling under the same inference budget.} Second, for solvable problems, we ask \emph{whether TTT can reduce the number of attempts required to reach the first correct solution}. The former targets extremely hard instances—for example, problems unsolved by the base model after 4,096 rollouts—while the latter measures how efficiently adaptation reaches a solution.

\subsection{Illustrative Task: \countdown{}}
\label{sec:exp_countdown}

\begin{figure}[!htbp]
    \centering
    \vspace{-1em}
    \begin{subfigure}[t]{0.48\linewidth}
        \centering
        \includegraphics[width=\linewidth]{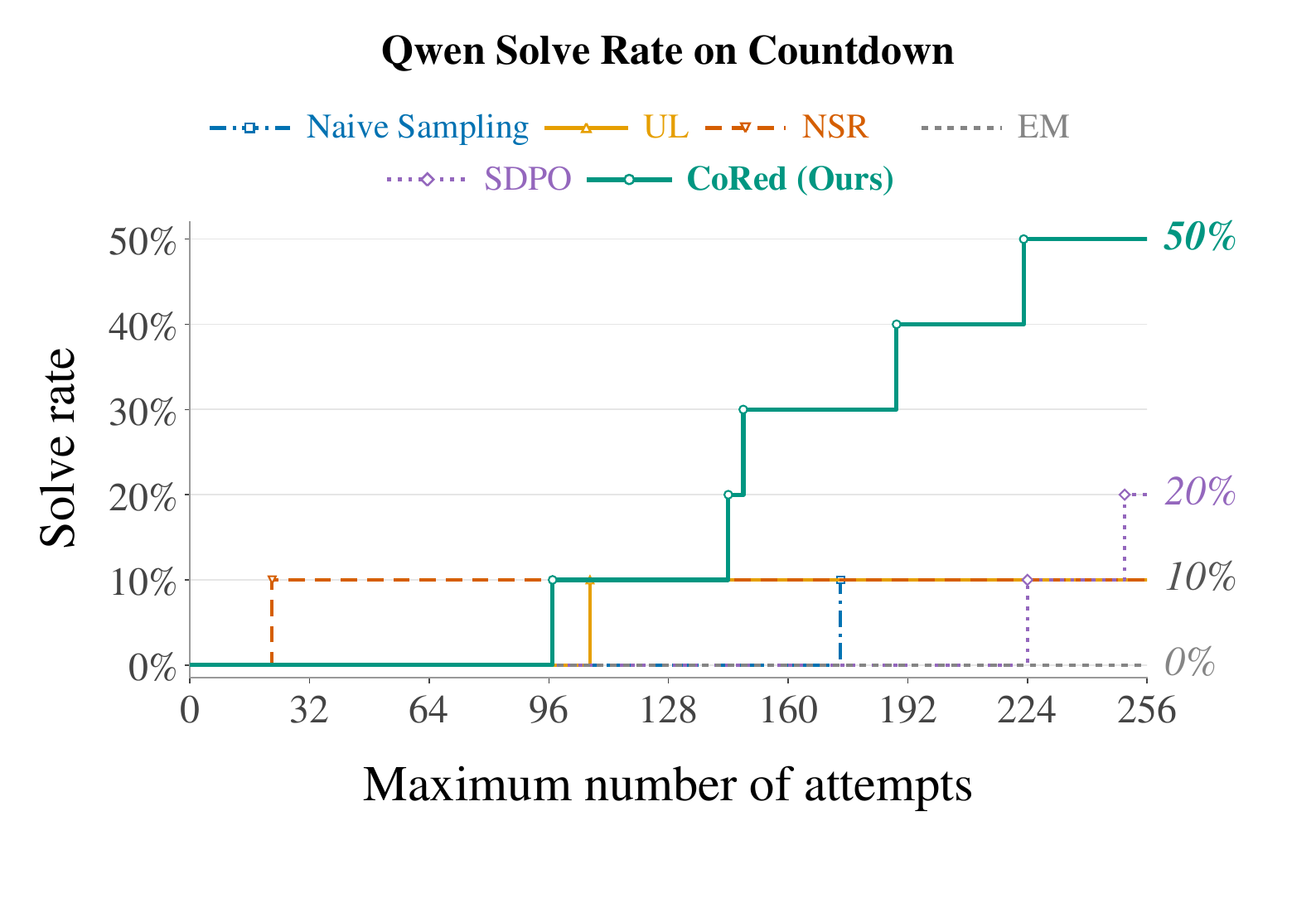}
        \vspace{-3em}
        \phantomsubcaption
        \label{fig:qwen-countdown-solve-rate}
    \end{subfigure}
    \hfill
    \begin{subfigure}[t]{0.48\linewidth}
        \centering
        \includegraphics[width=\linewidth]{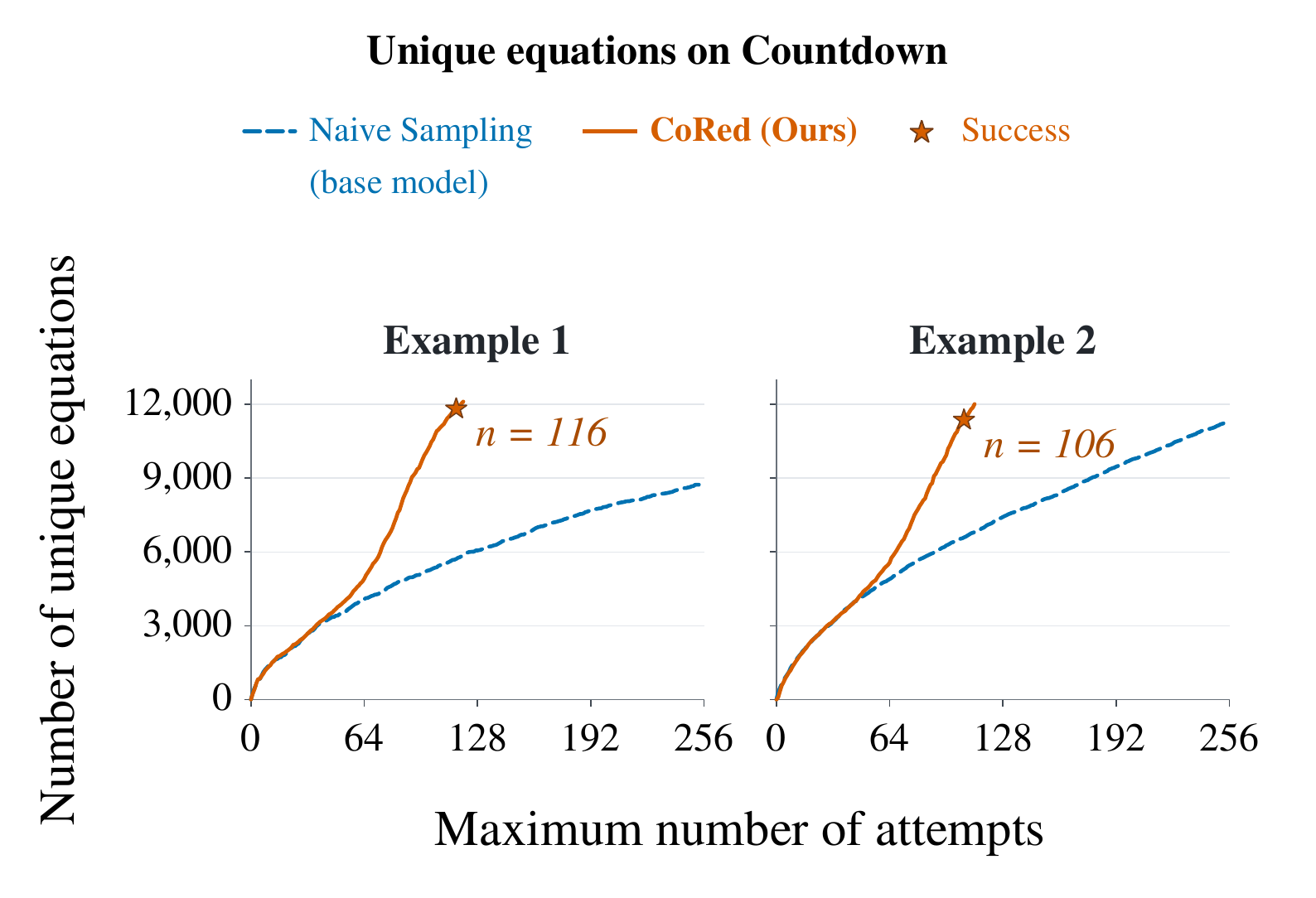}
        \vspace{-3em}
        \phantomsubcaption
        \label{fig:qwen-countdown-cases}
    \end{subfigure}
    \vspace{-1em}
    \caption{ (left) \methodname{} solves more problems within 256 attempts than all baselines. (right) Number of unique equations in rollouts from countdown problems. Compared with naive sampling, \methodname{} generates more unique equations and solves more problems which naive sampling cannot solve.}
    \label{fig:qwen-countdown}
    
\end{figure}



\countdown{} is an arithmetic reasoning game where a model forms a valid expression from a set of numbers to reach a target value (e.g., composing \texttt{\small {40,19,23,7}} to get \texttt{\small 29} with \texttt{\small 40+19-23-7=29}). We use this task for analysis because its rollouts allow easy inspection of intermediate computations.

\textbf{Setup.}
We construct a challenging subset of \countdown{} instances. In this setting, we evaluate only Qwen3-4B-Instruct, as Llama-3.2-3B-Instruct fails completely. To focus on non-trivial cases, we select 10 problems that naive sampling fails to solve within 128 attempts, allocating a total budget of 256 attempts per problem. See Appendix~\ref{sec:appendix:data} for details

\textbf{Results.}
Figure~\ref{fig:qwen-countdown} (left) reports the cumulative solve rate (y-axis) as a function of the total number of attempts (x-axis). Compared with naive sampling from the frozen base model, two test-time training methods, \methodname{} and \textsc{SDPO}, solve more problems under the same attempt budget, indicating that parameter adaptation can improve the effective use of inference-time computation. Among the evaluated methods, \methodname{} achieves the strongest overall performance.

\textbf{Test-time Training Encourages Exploration.} We analyze how TTT changes rollout behavior by tracking the cumulative number of unique intermediate equations, extracted with regular expressions and deduplicated, across sampled trajectories. Figure~\ref{fig:qwen-countdown} (right) shows that \methodname{} accumulates distinct equations substantially faster than naive sampling from the frozen base model. On the two representative problems, it produces approximately $2\times$ as many unique equations within 128 attempts and finds correct solutions, whereas naive sampling finds none within 256 attempts. This suggests that learning from failures changes subsequent generations to explore a broader and different set of intermediate computations, which may explain the improved sample efficiency of failure-only TTT.

\subsection{Results on Math Problems}
\label{exp:math}


\textbf{Setup.}
We construct model-dependent hard subsets from OlympiadBench~\citep{olympiad}, AIME(24-26), and HMMT~\citep{matharena}. We evaluate Qwen3-4B-Instruct and Llama-3.2-3B-Instruct, retaining only problems that naive sampling from the corresponding frozen base model fails to solve within 1,024 and 256 attempts, respectively. Due to the computational cost of performing test-time training separately for each problem instance, we subsample each hard subset to 30 problems. We allocate a total budget of 4,096 attempts per problem. Additional details on dataset construction and composition are provided in Appendix~\ref{sec:appendix:data}.

\begin{figure}[t]
    \centering
    \vspace{-1em}
    \captionsetup{skip=12pt}
    \captionsetup[subfigure]{skip=10pt}
    \begin{subfigure}[t]{0.48\linewidth}
        \centering
        \includegraphics[width=\linewidth]{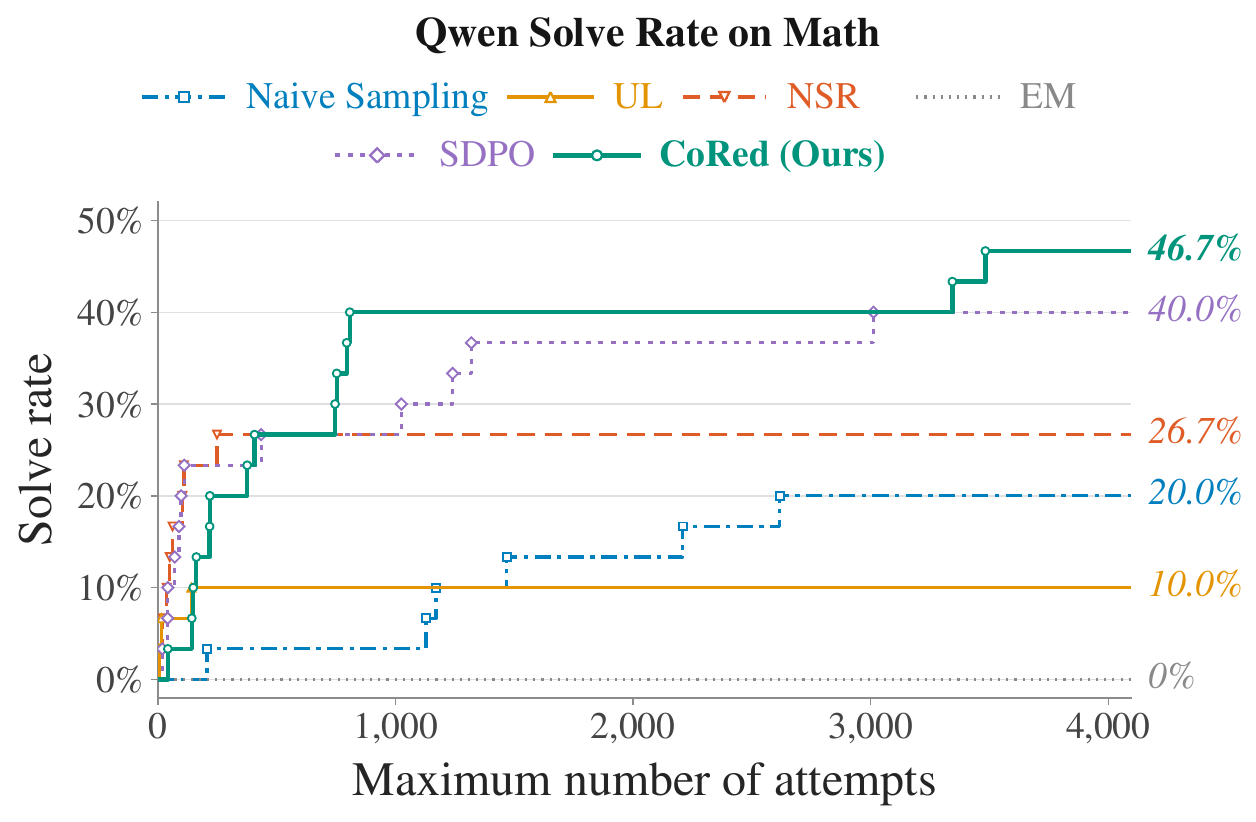}
        \vspace{-2em}
        \phantomsubcaption
        \label{fig:qwen-math-nokl}
    \end{subfigure}
    \hfill
    \begin{subfigure}[t]{0.5\linewidth}
        \centering
        \includegraphics[width=\linewidth]{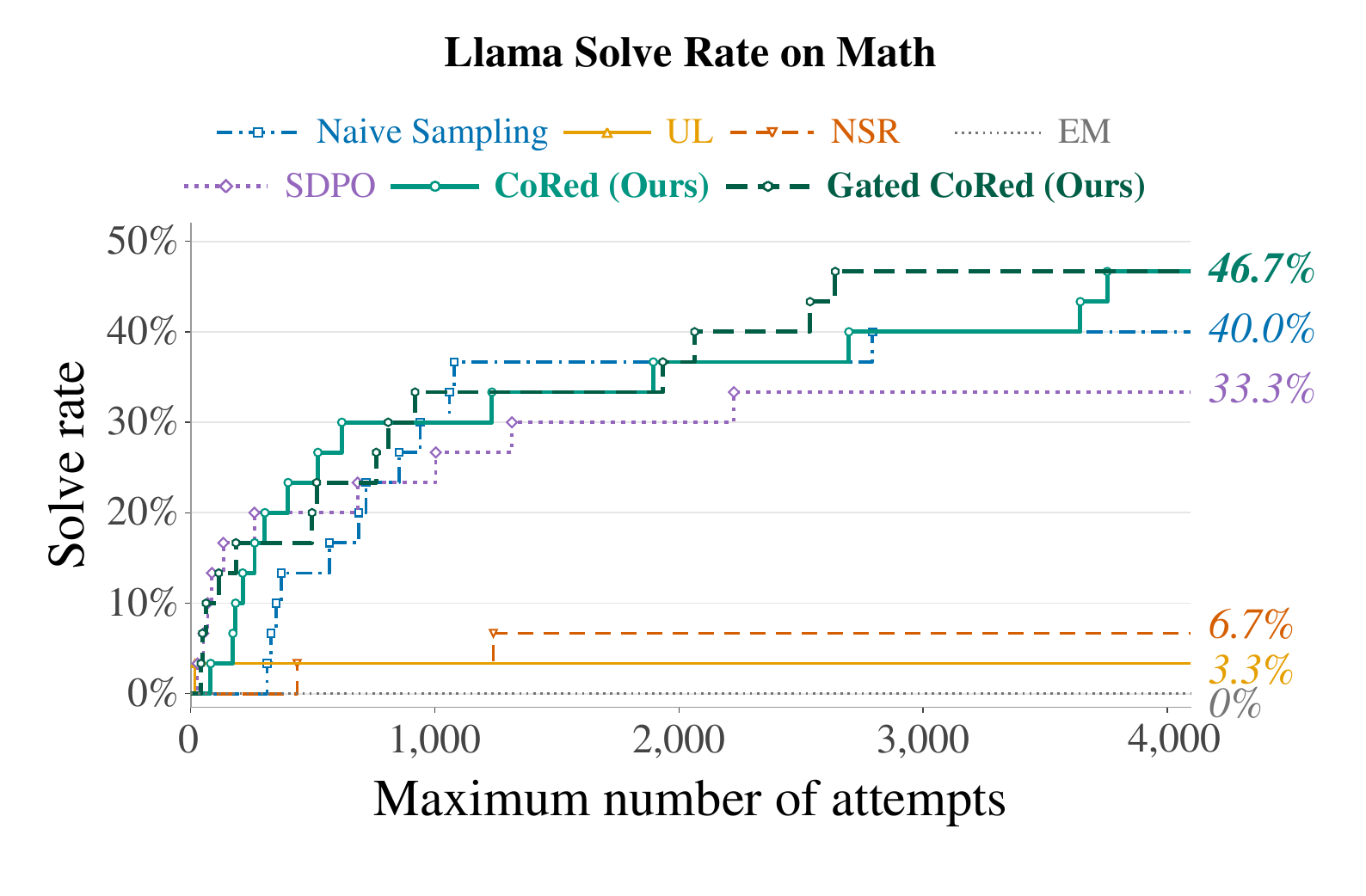}
        \vspace{-2em}
        \phantomsubcaption
        \label{fig:llama-math-nokl}
    \end{subfigure}
    \vspace{-1em}
    \caption{
        Solve rate on hard math problems as a function of the
        maximum number of attempts per problem, comparing \methodname{}
        with baselines across Qwen3-4B-Instruct and Llama3.2-3B-Instruct.}
    \label{fig:math-nokl}
    \vspace{-1.5em}
\end{figure}




\textbf{Results.}
Figure~\ref{fig:math-nokl} reports the solve rate as a function of the maximum number of attempts. Overall, the results demonstrate \textbf{substantial benefits from test-time training} even when the model learns exclusively from failed rollouts.

\textbf{Test-time training improves problem solvability.}
Compared with naive sampling from the frozen base model, several TTT methods solve more problems within the same attempt budget. On Qwen3-4B-Instruct, \methodname{}, \textsc{SDPO}, and \textsc{NSR} all improve over naive sampling, with \methodname{} achieving a solve rate of $46.7\%$ compared with $20.0\%$ for the base model. On Llama-3.2-3B-Instruct, \methodname{} likewise improves over naive sampling, whereas the other baselines fail to surpass it. We observe that naive \textsc{UL}, \textsc{NSR}, and \textsc{EM} often degenerate after many rounds of test-time updates, eventually yielding performance below naive sampling. Overall, \methodname{} achieves the strongest performance among the evaluated TTT methods.

\textbf{Failure-only TTT also improves sample efficiency.}
This advantage is already apparent at substantially smaller attempt budgets. On Qwen3, \methodname{} solves $40\%$ of the problems within 1,000 attempts, while naive sampling remains below $10\%$. Across both models, \methodname{} generally achieves higher solve rates than naive sampling and the strongest competing baseline, \textsc{SDPO}, at comparable attempt budgets. Our primary evaluation measures efficiency in terms of the number of attempts; in \S\ref{sec:abalation}, we further show that these gains in sample efficiency can translate into wall-clock efficiency despite the additional gradient updates required by TTT.

\begin{figure}[t]
    \centering
    \captionsetup{skip=12pt}
    \captionsetup[subfigure]{skip=10pt}
    \begin{subfigure}[t]{0.48\linewidth}
        \centering
        \includegraphics[width=\linewidth]{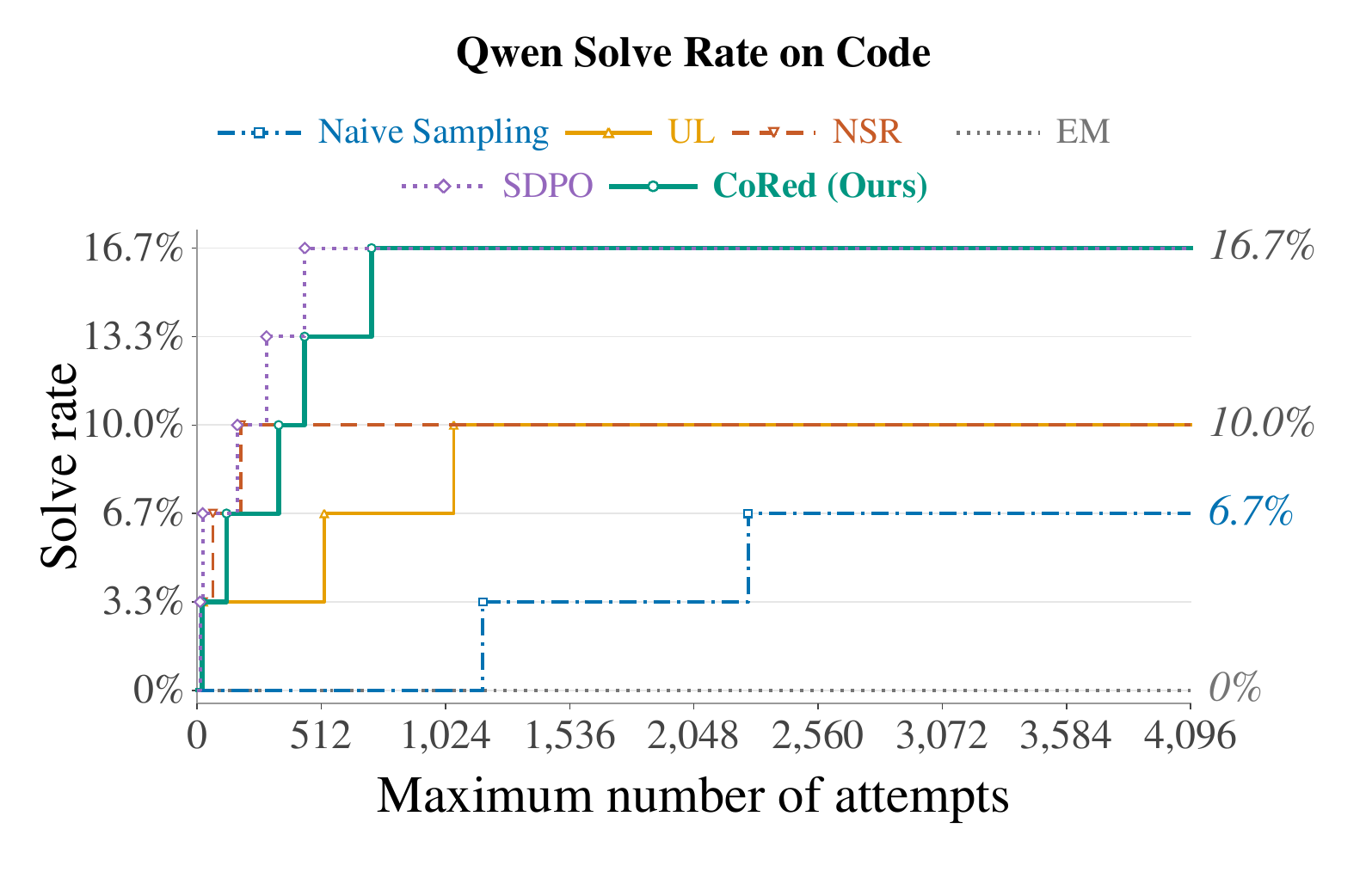}
        \vspace{-2em}
        \phantomsubcaption
        \label{fig:qwen-code-nokl}
    \end{subfigure}\hfill
    \begin{subfigure}[t]{0.48\linewidth}
        \centering
        \includegraphics[width=\linewidth]{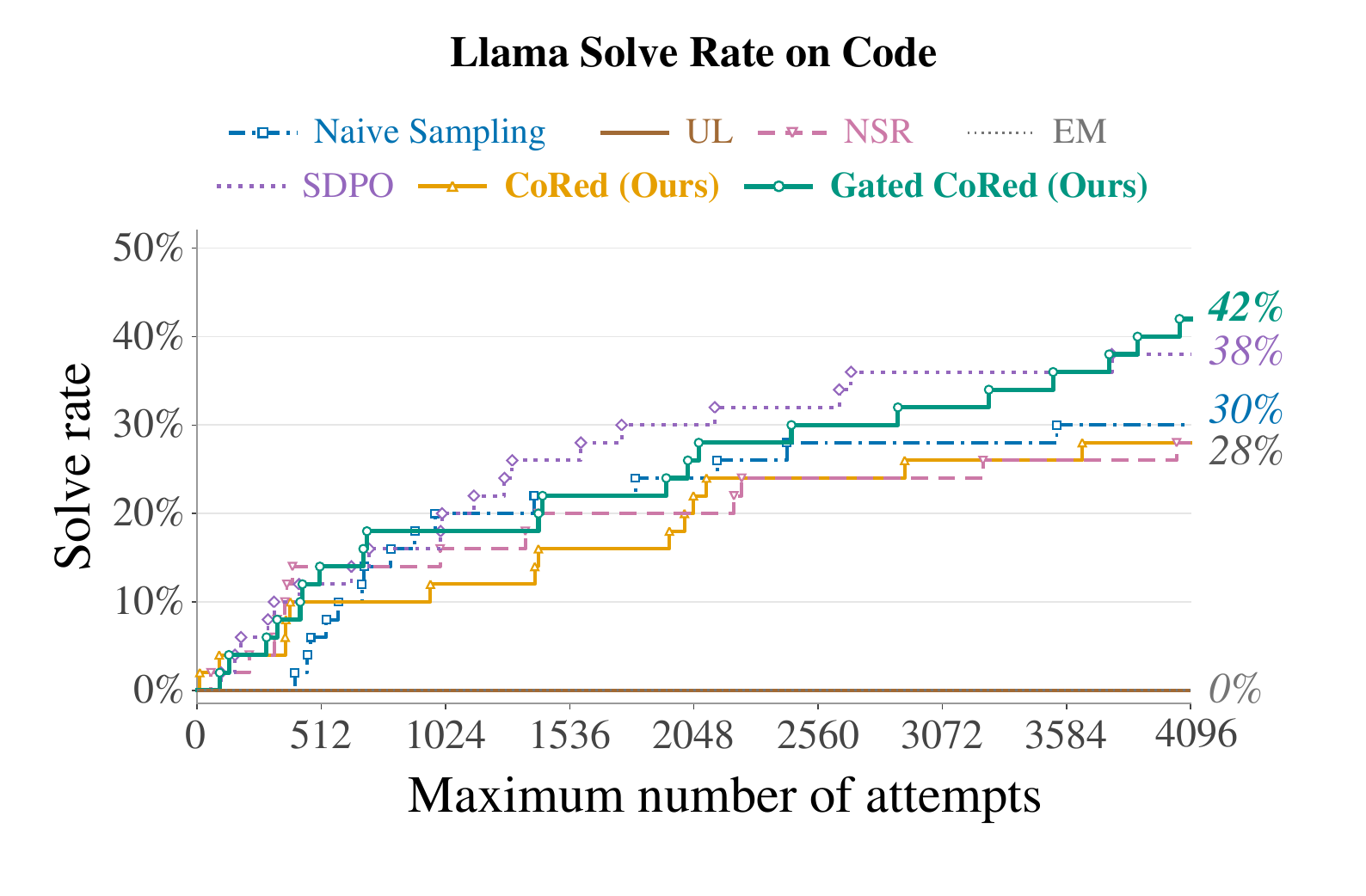}
        \vspace{-2em}
        \phantomsubcaption
        \label{fig:llama-code-all}
    \end{subfigure}
    \vspace{-1.5em}
    \caption{
        Solve rate on hard code problems as a function of the
        maximum number of attempts per problem, comparing \methodname{}
        with naive sampling and test-time training baselines across two models.
    }
    \label{fig:code-figure}
    \vspace{-1.5em}
\end{figure}

\subsection{Results on Code Problems}
\label{exp:code}

\textbf{Setup.}
We evaluate on hard Codeforces problems from the CodeContests benchmark~\citep{alphacode}. We construct model-dependent hard subsets by retaining problems that naive sampling from the corresponding frozen base model fails to solve within 1,024 attempts for Qwen3-4B-Instruct and 256 attempts for Llama-3.2-3B-Instruct. We then subsample 30 problems for Qwen and 50 problems for Llama. Each method is evaluated with a maximum budget of 4,096 attempts per problem. Further details on dataset construction are provided in Appendix~\ref{sec:appendix:data}.

\textbf{Results.}
Figure~\ref{fig:code-figure} reports the solve rate as a function of the maximum number of attempts per problem. We observe trends consistent with the math experiments, demonstrating that \textbf{failure-only test-time training also provides substantial gains on coding tasks}. Under a budget of 4,096 attempts, TTT methods, especially \methodname{} and \textsc{SDPO}, solve more problems than naive sampling from the frozen base model. On Qwen3, \methodname{} solves $2.5\times$ as many problems as naive sampling. We also observe substantial improvements in sample efficiency. At matched solve rates, \methodname{} requires approximately $8\times$ fewer attempts than naive sampling on Qwen3 and about $2\times$ fewer attempts on Llama-3.2. Overall, the results indicate that failure-only TTT can improve both solve rate and sample efficiency.\looseness=-1

\subsection{Ablations \& Analysis}
\label{sec:abalation}

\begin{wrapfigure}{r}{0.45\textwidth}
    \centering
    \vspace{-4em}
    \includegraphics[width=\linewidth]{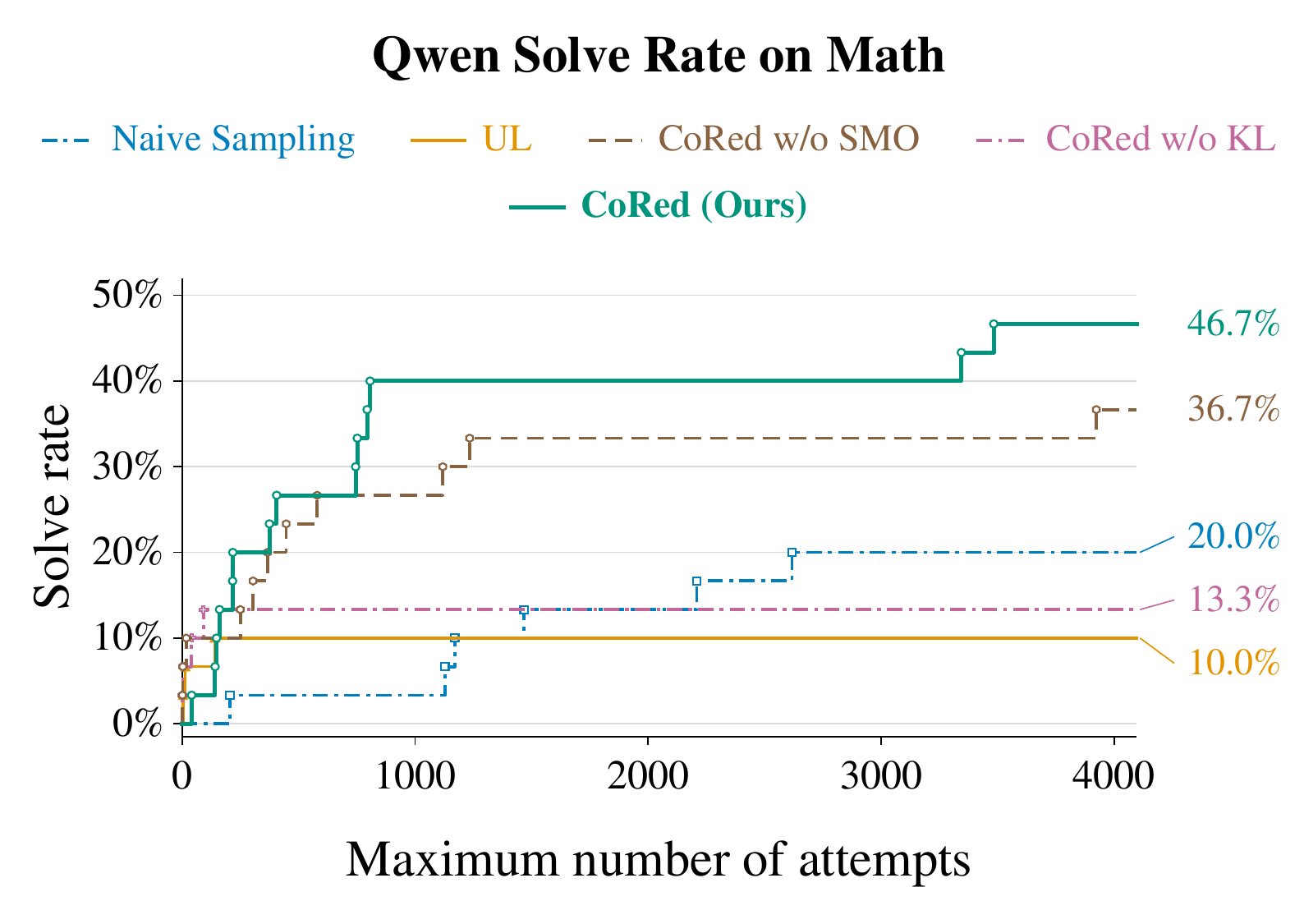}
    \captionsetup{skip=3pt}
    \caption{Ablation study. Removing either SMO or KL from \methodname{} leads to degraded performance.}
    \label{fig:qwen-math-all}
    \label{fig:ablation-figure}
    \vspace{-2em}
\end{wrapfigure}

\textbf{Ablations: Importance of SMO and KL Constraint.}
Recall that \methodname{} integrates SMO to reshape the negative objective and a KL constraint to control distributional drift. We isolate the contribution of each component by evaluating variants of \methodname{} with SMO or the KL constraint removed.

We report results on math problems with Qwen3-4B-Instruct (see Appendix~\ref{sec:appendix:llama-ablation} for results with Llama-3.2-3B). As shown in Figure~\ref{fig:ablation-figure}, \textbf{removing either component degrades both final solve rate and sample efficiency}. In particular, removing the KL constraint (\textsc{CoRed w/o KL}) leads to more severe degeneration, indicating its importance for preserving generation quality. Removing SMO (\textsc{CoRed w/o SMO}) consistently weakens performance, suggesting that reshaping the negative penalty improves the effectiveness of failure-only updates. Combining both components yields the strongest and most stable performance.

\begin{wraptable}{r}{0.3\textwidth}
\vspace{-1em}
\centering
\small
\setlength{\tabcolsep}{4pt}
\resizebox{\linewidth}{!}{%
\begin{tabular}{@{}lrr@{}}
\toprule
 & \shortstack[r]{Avg.\\Sampling (s)} & \shortstack[r]{Avg.\\Gradient (s)} \\
\midrule
Llama-3.2-3B-Ins & 5.45  & 0.48  \\
Qwen3-4B-Ins     & 12.85 & 3.35 \\
\bottomrule
\end{tabular}
}
\caption{Mean sampling and gradient-update time for \methodname{} per rollout.}
\label{tab:ttt_latency}
\vspace{-1.5em}
\end{wraptable}

\textbf{Analysis: Runtime Efficiency.}
Our primary metric is the number of attempts, motivated by settings in which evaluation or verification is the main bottleneck. Since TTT additionally incurs the cost of gradient updates, we also examine whether improvements in sample efficiency translate into wall-clock savings. Table~\ref{tab:ttt_latency} reports the average time required for sampling and gradient updates per rollout on math problems. The update overhead is relatively small: approximately 9\% of the sampling time for Llama-3.2-3B-Instruct and 26\% for Qwen3-4B-Instruct. Consequently, reductions in the number of required attempts can outweigh the additional optimization cost. Figure~\ref{fig:qwen-time} compares \methodname{} with naive sampling on the Qwen math problems from \S\ref{exp:math}. At a budget of 8 hours per problem, \methodname{} solves approximately 40\% of the problems, compared with less than 20\% for naive sampling (see Appendix~\ref{appendix:estimated-time}).

\textbf{Analysis: Robustness Across Random Seeds.}
To assess sensitivity to randomness, we reran \methodname{} with multiple seeds on subsets of the Qwen3-4B-Instruct math and coding problems. The results remained consistent across seeds and did not change our conclusions; see Appendix~\ref{app:multi_seed}.

\textbf{Discussion: Effects of Token Gating.} Our experiments show that SMO consistently improves performance across models and tasks by smoothly reshaping negative pressure. On Llama-3.2-3B-Instruct, a more aggressive entropy-gated variant can perform better. We attribute this behavior to the highly skewed token-probability distribution produced by Llama. Figure~\ref{fig:token-prob-hist} shows that more than $90\%$ of sampled tokens have probability above $0.9$ (see Appendix~\ref{appendix:histogram}), so masking updates to low-entropy, high-confidence positions can better concentrate negative updates on uncertain decisions. This result motivates adaptive mechanisms that adjust the strength or form of redistribution to the evolving token-probability or entropy distribution during TTT.

\section{Related Work}
\textbf{Test-Time Training.}
\emph{Test-time scaling} keeps model parameters fixed and spends extra inference compute on repeated sampling, aggregation, verification, or search~\citep{self-consistency,tree-of-thoughts,test-time-scaling}. \emph{Test-time training} (TTT) instead adapts the parameters to each target instance. Early TTT methods fine-tune on examples retrieved or selected near the test input~\citep{ttt-nn,efficient-ttt}. More recent methods optimize a reward at test time. TTT-Discover~\citep{ttt-discover} combines an entropic reward objective with candidate reuse. Other works~\citep{evotune, thetaevolve} pair parameter updates with evolutionary search and TTRL~\citep{ttrl} builds pseudo-rewards from majority voting. Test-time adaptation has produced strong results in autocorrelation inequalities, algorithm design, and GPU kernel optimization~\citep{ttt-discover,alphaproof,akyurek2025ttt,evosearchagent, uncertainttt}.  Our setting differs in the feedback available during adaptation. Existing instance-specific approaches generally rely on graded scalar rewards to distinguish more promising candidates. We instead study TTT when the verifier provides only binary failure before the first success, with no fine-grained signal indicating which failed trajectory is preferable. This motivates \methodname{}, which treats adaptation in this regime as controlled redistribution of the model's predictive distribution.

\textbf{Continual Learning.}
Our work is also related to continual learning, where models must acquire new information while preserving useful capabilities learned previously. Recent work on LMs studies continual pretraining and knowledge acquisition~\citep{jang2022continual,ke2023continual}, sequential task and instruction learning~\citep{scialom2022continual,yin2022contintin}, and methods for reducing interference during repeated adaptation. Representative approaches include replay or self-generated rehearsal~\citep{huang2024rehearsal,wang2024inscl,feng2026forever}, selective knowledge distillation~\citep{he2024seekr}, and parameter-efficient methods that isolate or constrain update directions~\citep{wang2023olora,wang2025gorp,qiao2026merge,yang2026slora}. Recent analyses also connect forgetting to distributional drift from the base model~\citep{zheng2025spurious,shenfeld2026razor}, motivating self-distillation and on-policy replay methods that better preserve the original policy~\citep{shenfeld2026sdft,chen2026opr}. While continual learning typically concerns adaptation across a sequence of tasks, our setting performs aggressive adaptation to a \emph{single} test problem; nevertheless, its mechanisms for controlling interference and policy drift are closely related to the regularization used in \methodname{}.
\section{Conclusion}
We study test-time training from failures alone, where models receive no fine-grained scalar reward. Across challenging \countdown{}, math, and coding problems, we benchmark existing approaches and introduce Controlled Redistribution (\methodname{}), which combines a smoothed negative-learning objective with a base-policy KL constraint. Our results show that failure-only TTT can improve both first-success sample efficiency and problem solvability, including on instances rarely or never solved by repeated sampling from the fixed base model. Analysis on \countdown{} further suggests that these gains arise in part from reshaping subsequent exploration. Overall, our findings establish failure-only TTT as a viable inference-time adaptation regime.

\subsection*{AI use statement}
Generative AI tools were used to support improvements in writing quality and to assist with debugging code. The authors carefully reviewed all AI-supported material and remain fully responsible for the final manuscript, its claims, and all associated artifacts.


\bibliography{references}

@inproceedings{self-consistency,
  title     = {Self-Consistency Improves Chain of Thought Reasoning
               in Language Models},
  author    = {Wang, Xuezhi and Wei, Jason and Schuurmans, Dale
               and Le, Quoc V. and Chi, Ed H. and Narang, Sharan
               and Chowdhery, Aakanksha and Zhou, Denny},
  booktitle = {International Conference on Learning Representations},
  year      = {2023}
}

@inproceedings{tree-of-thoughts,
  title     = {Tree of Thoughts: Deliberate Problem Solving
               with Large Language Models},
  author    = {Yao, Shunyu and Yu, Dian and Zhao, Jeffrey
               and Shafran, Izhak and Griffiths, Thomas L.
               and Cao, Yuan and Narasimhan, Karthik},
  booktitle = {Advances in Neural Information Processing Systems},
  volume    = {36},
  year      = {2023}
}

@inproceedings{test-time-scaling,
  title     = {Scaling {LLM} Test-Time Compute Optimally Can Be
               More Effective than Scaling Parameters for Reasoning},
  author    = {Snell, Charlie and Lee, Jaehoon and Xu, Kelvin
               and Kumar, Aviral},
  booktitle = {International Conference on Learning Representations},
  year      = {2025}
}

@inproceedings{ttt-nn,
  title     = {Test-Time Training on Nearest Neighbors
               for Large Language Models},
  author    = {Hardt, Moritz and Sun, Yu},
  booktitle = {International Conference on Learning Representations},
  year      = {2024}
}

@inproceedings{efficient-ttt,
  title     = {Efficiently Learning at Test-Time:
               Active Fine-Tuning of {LLM}s},
  author    = {H{\"u}botter, Jonas and Bongni, Sascha
               and Hakimi, Ido and Krause, Andreas},
  booktitle = {International Conference on Learning Representations},
  year      = {2025}
}

@inproceedings{ttrl,
  title     = {{TTRL}: Test-Time Reinforcement Learning},
  author    = {Zuo, Yuxin and Zhang, Kaiyan and Sheng, Li
               and Qu, Shang and Cui, Ganqu and Zhu, Xuekai
               and Li, Haozhan and Zhang, Yuchen and Long, Xinwei
               and Hua, Ermo and Qi, Biqing and Sun, Youbang
               and Ma, Zhiyuan and Yuan, Lifan and Ding, Ning
               and Zhou, Bowen},
  booktitle = {Advances in Neural Information Processing Systems},
  volume    = {38},
  year      = {2025}
}

@article{ttt-discover,
  title         = {Learning to Discover at Test Time},
  author        = {Yuksekgonul, Mert and Koceja, Daniel and Li, Xinhao
                   and Bianchi, Federico and McCaleb, Jed
                   and Wang, Xiaolong and Kautz, Jan and Choi, Yejin
                   and Zou, James and Guestrin, Carlos and Sun, Yu},
  journal       = {arXiv preprint arXiv:2601.16175},
  eprint        = {2601.16175},
  archivePrefix = {arXiv},
  year          = {2026}
}

@inproceedings{evotune,
  title     = {Algorithm Discovery with {LLM}s:
               Evolutionary Search Meets Reinforcement Learning},
  author    = {Surina, Anja and Mansouri, Amin
               and Quaedvlieg, Lars C. P. M. and Seddas, Amal
               and Viazovska, Maryna and Abbe, Emmanuel
               and Gulcehre, Caglar},
  booktitle = {Conference on Language Modeling},
  year      = {2025}
}

@inproceedings{thetaevolve,
  title     = {{ThetaEvolve}: Test-Time Learning on Open Problems},
  author    = {Wang, Yiping and Su, Shao-Rong and Zeng, Zhiyuan
               and Xu, Eva and Ren, Liliang and Yang, Xinyu
               and Huang, Zeyi and He, Xuehai and Ma, Luyao
               and Peng, Baolin and Cheng, Hao and He, Pengcheng
               and Chen, Weizhu and Wang, Shuohang
               and Du, Simon Shaolei and Shen, Yelong},
  booktitle = {International Conference on Machine Learning},
  year      = {2026}
}

@inproceedings{akyurek2025ttt,
  title     = {The Surprising Effectiveness of Test-Time Training
               for Few-Shot Learning},
  author    = {Aky{\"u}rek, Ekin and Damani, Mehul and Zweiger, Adam
               and Qiu, Linlu and Guo, Han and Pari, Jyothish
               and Kim, Yoon and Andreas, Jacob},
  booktitle = {Proceedings of the 42nd International Conference
               on Machine Learning},
  series    = {Proceedings of Machine Learning Research},
  volume    = {267},
  pages     = {942--963},
  publisher = {PMLR},
  year      = {2025}
}

@article{alphaproof,
  title   = {Olympiad-Level Formal Mathematical Reasoning
             with Reinforcement Learning},
  author  = {Hubert, Thomas and Mehta, Rishi and Sartran, Laurent
             and Horv{\'a}th, Mikl{\'o}s Z. and {\v{Z}}u{\v{z}}i{\'c}, Goran
             and Wieser, Eric and Huang, Aja and Schrittwieser, Julian
             and Schroecker, Yannick and Masoom, Hussain
             and Bertolli, Ottavia and Zahavy, Tom and Mandhane, Amol
             and Yung, Jessica and Beloshapka, Iuliya and Ibarz, Borja
             and Veeriah, Vivek and Yu, Lei and Nash, Oliver
             and Lezeau, Paul and Mercuri, Salvatore and S{\"o}nne, Calle
             and Mehta, Bhavik and Davies, Alex and Zheng, Daniel
             and Pedregosa, Fabian and Li, Yin and von Glehn, Ingrid
             and Rowland, Mark and Albanie, Samuel and Velingker, Ameya
             and Schmitt, Simon and Lockhart, Edward and Hughes, Edward
             and Michalewski, Henryk and Sonnerat, Nicolas
             and Hassabis, Demis and Kohli, Pushmeet and Silver, David},
  journal = {Nature},
  volume  = {651},
  number  = {8106},
  pages   = {607--613},
  year    = {2026},
  doi     = {10.1038/s41586-025-09833-y}
}

@inproceedings{jang2022continual,
  title={Towards Continual Knowledge Learning of Language Models},
  author={Jang, Joel and Ye, Seonghyeon and Yang, Sohee and Shin, Joongbo
          and Han, Janghoon and Kim, Gyeonghun and Choi, Stanley Jungkyu
          and Seo, Minjoon},
  booktitle={International Conference on Learning Representations},
  year={2022}
}

@inproceedings{ke2023continual,
  title={Continual Pre-training of Language Models},
  author={Ke, Zixuan and Shao, Yijia and Lin, Haowei and Konishi, Tatsuya
          and Kim, Gyuhak and Liu, Bing},
  booktitle={International Conference on Learning Representations},
  year={2023}
}

@inproceedings{scialom2022continual,
  title={Fine-tuned Language Models are Continual Learners},
  author={Scialom, Thomas and Chakrabarty, Tuhin and Muresan, Smaranda},
  booktitle={Proceedings of the 2022 Conference on Empirical Methods
             in Natural Language Processing},
  pages={6107--6122},
  publisher={Association for Computational Linguistics},
  year={2022},
  doi={10.18653/v1/2022.emnlp-main.410}
}

@inproceedings{yin2022contintin,
  title={{C}on{T}in{T}in: Continual Learning from Task Instructions},
  author={Yin, Wenpeng and Li, Jia and Xiong, Caiming},
  booktitle={Proceedings of the 60th Annual Meeting of the
             Association for Computational Linguistics
             (Volume 1: Long Papers)},
  pages={3062--3072},
  publisher={Association for Computational Linguistics},
  year={2022},
  doi={10.18653/v1/2022.acl-long.218}
}

@inproceedings{huang2024rehearsal,
  title={Mitigating Catastrophic Forgetting in Large Language Models
         with Self-Synthesized Rehearsal},
  author={Huang, Jianheng and Cui, Leyang and Wang, Ante and Yang, Chengyi
          and Liao, Xinting and Song, Linfeng and Yao, Junfeng
          and Su, Jinsong},
  booktitle={Proceedings of the 62nd Annual Meeting of the
             Association for Computational Linguistics
             (Volume 1: Long Papers)},
  pages={1416--1428},
  publisher={Association for Computational Linguistics},
  year={2024},
  doi={10.18653/v1/2024.acl-long.77}
}

@inproceedings{wang2024inscl,
  title={{InsCL}: A Data-efficient Continual Learning Paradigm
         for Fine-tuning Large Language Models with Instructions},
  author={Wang, Yifan and Liu, Yafei and Shi, Chufan and Li, Haoling
          and Chen, Chen and Lu, Haonan and Yang, Yujiu},
  booktitle={Proceedings of the 2024 Conference of the North American
             Chapter of the Association for Computational Linguistics:
             Human Language Technologies (Volume 1: Long Papers)},
  pages={663--677},
  publisher={Association for Computational Linguistics},
  year={2024},
  doi={10.18653/v1/2024.naacl-long.37}
}

@inproceedings{he2024seekr,
  title={{SEEKR}: Selective Attention-Guided Knowledge Retention
         for Continual Learning of Large Language Models},
  author={He, Jinghan and Guo, Haiyun and Zhu, Kuan and Zhao, Zihan
          and Tang, Ming and Wang, Jinqiao},
  booktitle={Proceedings of the 2024 Conference on Empirical Methods
             in Natural Language Processing},
  pages={3254--3266},
  publisher={Association for Computational Linguistics},
  year={2024},
  doi={10.18653/v1/2024.emnlp-main.190}
}

@inproceedings{wang2023olora,
  title={Orthogonal Subspace Learning for Language Model
         Continual Learning},
  author={Wang, Xiao and Chen, Tianze and Ge, Qiming and Xia, Han
          and Bao, Rong and Zheng, Rui and Zhang, Qi and Gui, Tao
          and Huang, Xuanjing},
  booktitle={Findings of the Association for Computational Linguistics:
             EMNLP 2023},
  pages={10658--10671},
  publisher={Association for Computational Linguistics},
  year={2023},
  doi={10.18653/v1/2023.findings-emnlp.715}
}

@inproceedings{wang2025gorp,
  title={Continual Gradient Low-Rank Projection Fine-Tuning for {LLM}s},
  author={Wang, Chenxu and Lyu, Yilin and Sun, Zicheng and Jing, Liping},
  booktitle={Proceedings of the 63rd Annual Meeting of the
             Association for Computational Linguistics
             (Volume 1: Long Papers)},
  pages={14815--14829},
  publisher={Association for Computational Linguistics},
  year={2025},
  doi={10.18653/v1/2025.acl-long.721}
}

@inproceedings{qiao2026merge,
  title={Merge before Forget: A Single {LoRA} Continual Learning
         via Continual Merging},
  author={Qiao, Fuli and Mahdavi, Mehrdad},
  booktitle={International Conference on Learning Representations},
  year={2026}
}

@inproceedings{yang2026slora,
  title={{SLoRA}: Balancing Plasticity and Forgetting in Large
         Language Models for Continual Learning},
  author={Yang, Lina and Liao, Yusheng and Wang, Yanfeng and Wang, Yu},
  booktitle={Proceedings of the 64th Annual Meeting of the
             Association for Computational Linguistics
             (Volume 1: Long Papers)},
  pages={5437--5454},
  publisher={Association for Computational Linguistics},
  year={2026},
  doi={10.18653/v1/2026.acl-long.247}
}

@inproceedings{feng2026forever,
  title={{FOREVER}: Forgetting Curve-Inspired Memory Replay
         for Language Model Continual Learning},
  author={Feng, Yujie and Wang, Hao and Li, Jian and Chu, Xu
          and Kang, Zhaolu and Liu, Yiran and Wang, Yasha
          and Yu, Philip S. and Wu, Xiao-Ming},
  booktitle={Proceedings of the 64th Annual Meeting of the
             Association for Computational Linguistics
             (Volume 1: Long Papers)},
  pages={24945--24965},
  publisher={Association for Computational Linguistics},
  year={2026},
  doi={10.18653/v1/2026.acl-long.1144}
}

@inproceedings{zheng2025spurious,
  title={Spurious Forgetting in Continual Learning of Language Models},
  author={Zheng, Junhao and Cai, Xidi and Qiu, Shengjie and Ma, Qianli},
  booktitle={International Conference on Learning Representations},
  year={2025}
}

@inproceedings{shenfeld2026razor,
  title={{RL}'s Razor: Why Online Reinforcement Learning Forgets Less},
  author={Shenfeld, Idan and Pari, Jyothish and Agrawal, Pulkit},
  booktitle={International Conference on Learning Representations},
  year={2026}
}

@article{shenfeld2026sdft,
  title={Self-Distillation Enables Continual Learning},
  author={Shenfeld, Idan and Damani, Mehul and H{\"u}botter, Jonas
          and Agrawal, Pulkit},
  journal={arXiv preprint arXiv:2601.19897},
  year={2026}
}

@article{chen2026opr,
  title={On-Policy Replay for Continual Supervised Fine-Tuning},
  author={Chen, Yan and Zhu, Taojie and Zhang, Meng and Chen, Xin
          and Huang, Jiaqi and Xu, Dongyang and Wang, Yizhi},
  journal={arXiv preprint arXiv:2605.29495},
  year={2026}
}

@misc{nsr,
      title={The Surprising Effectiveness of Negative Reinforcement in LLM Reasoning}, 
      author={Xinyu Zhu and Mengzhou Xia and Zhepei Wei and Wei-Lin Chen and Danqi Chen and Yu Meng},
      year={2025},
      eprint={2506.01347},
      archivePrefix={arXiv},
      primaryClass={cs.CL},
      url={https://arxiv.org/abs/2506.01347}, 
}

@misc{sdpo,
      title={Reinforcement Learning via Self-Distillation}, 
      author={Jonas Hübotter and Frederike Lübeck and Lejs Behric and Anton Baumann and Marco Bagatella and Daniel Marta and Ido Hakimi and Idan Shenfeld and Thomas Kleine Buening and Carlos Guestrin and Andreas Krause},
      year={2026},
      eprint={2601.20802},
      archivePrefix={arXiv},
      primaryClass={cs.LG},
      url={https://arxiv.org/abs/2601.20802}, 
}

@misc{olympiad,
      title={OlympiadBench: A Challenging Benchmark for Promoting AGI with Olympiad-Level Bilingual Multimodal Scientific Problems}, 
      author={Chaoqun He and Renjie Luo and Yuzhuo Bai and Shengding Hu and Zhen Leng Thai and Junhao Shen and Jinyi Hu and Xu Han and Yujie Huang and Yuxiang Zhang and Jie Liu and Lei Qi and Zhiyuan Liu and Maosong Sun},
      year={2024},
      eprint={2402.14008},
      archivePrefix={arXiv},
      primaryClass={cs.CL},
      url={https://arxiv.org/abs/2402.14008}, 
}

@misc{lora,
      title={LoRA: Low-Rank Adaptation of Large Language Models}, 
      author={Edward J. Hu and Yelong Shen and Phillip Wallis and Zeyuan Allen-Zhu and Yuanzhi Li and Shean Wang and Lu Wang and Weizhu Chen},
      year={2021},
      eprint={2106.09685},
      archivePrefix={arXiv},
      primaryClass={cs.CL},
      url={https://arxiv.org/abs/2106.09685}, 
}

@misc{entropymin,
      title={One-shot Entropy Minimization}, 
      author={Zitian Gao and Lynx Chen and Haoming Luo and Joey Zhou and Bryan Dai},
      year={2025},
      eprint={2505.20282},
      archivePrefix={arXiv},
      primaryClass={cs.CL},
      url={https://arxiv.org/abs/2505.20282}, 
}

@misc{ult,
      title={Neural Text Generation with Unlikelihood Training}, 
      author={Sean Welleck and Ilia Kulikov and Stephen Roller and Emily Dinan and Kyunghyun Cho and Jason Weston},
      year={2019},
      eprint={1908.04319},
      archivePrefix={arXiv},
      primaryClass={cs.LG},
      url={https://arxiv.org/abs/1908.04319}, 
}

@inproceedings{kernelbot,
  title={KernelBot: A Competition Platform for Writing
         Heterogeneous {GPU} Code},
  author={Zhang, Alex L. and Sirovatka, Matej
          and Schultheis, Erik and Horowitz, Benjamin
          and Saroufim, Mark},
  booktitle={Championing Open-source Development in ML Workshop at ICML},
  year={2025}
}

@article{erdos,
  title={The Minimum Overlap Problem Revisited},
  author={Haugland, Jan Kristian},
  journal={arXiv preprint arXiv:1609.08000},
  year={2016}
}

@article{math-discovery,
  title={Mathematical Exploration and Discovery at Scale},
  author={Georgiev, Bogdan and G{\'o}mez-Serrano, Javier
          and Tao, Terence and Wagner, Adam Zsolt},
  journal={arXiv preprint arXiv:2511.02864},
  year={2025}
}

@article{alphacode,
  title={Competition-level code generation with AlphaCode},
  author={Li, Yujia and Choi, David and Chung, Junyoung and Kushman, Nate
          and Schrittwieser, Julian and Leblond, R{\'e}mi and Eccles, Tom
          and Keeling, James and Gimeno, Felix and Dal Lago, Agustin
          and others},
  journal={Science},
  volume={378},
  number={6624},
  pages={1092--1097},
  year={2022},
  publisher={American Association for the Advancement of Science}
}

@misc{doesrlvt,
      title={Does Reinforcement Learning Really Incentivize Reasoning Capacity in LLMs Beyond the Base Model?}, 
      author={Yang Yue and Zhiqi Chen and Rui Lu and Andrew Zhao and Zhaokai Wang and Yang Yue and Shiji Song and Gao Huang},
      year={2025},
      eprint={2504.13837},
      archivePrefix={arXiv},
      primaryClass={cs.AI},
      url={https://arxiv.org/abs/2504.13837}, 
}

@misc{beyond80,
      title={Beyond the 80/20 Rule: High-Entropy Minority Tokens Drive Effective Reinforcement Learning for LLM Reasoning}, 
      author={Shenzhi Wang and Le Yu and Chang Gao and Chujie Zheng and Shixuan Liu and Rui Lu and Kai Dang and Xionghui Chen and Jianxin Yang and Zhenru Zhang and Yuqiong Liu and An Yang and Andrew Zhao and Yang Yue and Shiji Song and Bowen Yu and Gao Huang and Junyang Lin},
      year={2025},
      eprint={2506.01939},
      archivePrefix={arXiv},
      primaryClass={cs.CL},
      url={https://arxiv.org/abs/2506.01939}, 
}

@article{Yang2025Qwen3TR,
  title={Qwen3 Technical Report},
  author={An Yang and Anfeng Li and Baosong Yang and Beichen Zhang and Binyuan Hui and Bo Zheng and Bowen Yu and Chang Gao and Chengen Huang and Chenxu Lv and Chujie Zheng and Dayiheng Liu and Fan Zhou and Fei Huang and Feng Hu and Hao Ge and Haoran Wei and Huan Lin and Jialong Tang and Jian Yang and Jianhong Tu and Jianwei Zhang and Jianxin Yang and Jiaxin Yang and Jingren Zhou and Jingren Zhou and Junyan Lin and Kai Dang and Keqin Bao and Ke‐Pei Yang and Le Yu and Li-Chun Deng and Mei Li and Min Xue and Mingze Li and Pei Zhang and Peng Wang and Qin Zhu and Rui Men and Ruize Gao and Shi-Qiang Liu and Shuang Luo and Tianhao Li and Tianyi Tang and Wenbiao Yin and Xingzhang Ren and Xinyu Wang and Xinyu Zhang and Xuancheng Ren and Yang Fan and Yang Su and Yi-Chao Zhang and Yinger Zhang and Yu Wan and Yuqiong Liu and Zekun Wang and Zeyu Cui and Zhenru Zhang and Zhipeng Zhou and Zihan Qiu},
  journal={ArXiv},
  year={2025},
  volume={abs/2505.09388},
  url={https://api.semanticscholar.org/CorpusID:278602855}
}

@article{dubey2024llama,
  title={{The Llama 3 herd of models}},
  author={{Llama-3 Team}},
  journal={arXiv preprint arXiv:2407.21783},
  year={2024},
}

@misc{emergent_rl,
      title={Emergent Hierarchical Reasoning in LLMs through Reinforcement Learning}, 
      author={Haozhe Wang and Qixin Xu and Che Liu and Junhong Wu and Fangzhen Lin and Wenhu Chen},
      year={2025},
      eprint={2509.03646},
      archivePrefix={arXiv},
      primaryClass={cs.AI},
      url={https://arxiv.org/abs/2509.03646}, 
}

@misc{matharena,
  author       = {Mislav Balunovi{\'c} and Jasper Dekoninck and Ivo Petrov and Nikola Jovanovi{\'c} and Martin Vechev},
  title        = {MathArena: Evaluating LLMs on Uncontaminated Math Competitions},
  year         = {2025},
  month        = feb,
  howpublished = {\url{https://matharena.ai/}},
}

@misc{countdown,
  author       = {{gauravrghosal}},
  title        = {countdown\_hard: A Hard Split of the Countdown Arithmetic Puzzle},
  year         = {2026},
  howpublished = {Hugging Face dataset},
  url          = {https://huggingface.co/datasets/gauravrghosal/countdown_hard},
  note         = {Revision \texttt{c879adf}}
}

@misc{evosearchagent,
      title={PACEvolve++: Improving Test-time Learning for Evolutionary Search Agents}, 
      author={Minghao Yan and Bo Peng and Benjamin Coleman and Ziqi Chen and Zhouhang Xie and Shuo Chen and Zhankui He and Noveen Sachdeva and Weili Wang and Ed H. Chi and Shivaram Venkataraman and Wang-Cheng Kang and Derek Zhiyuan Cheng and Beidou Wang},
      year={2026},
      eprint={2605.07039},
      archivePrefix={arXiv},
      primaryClass={cs.LG},
      url={https://arxiv.org/abs/2605.07039}, 
}

@misc{uncertainttt,
      title={Epistemic Uncertainty for Test-Time Discovery}, 
      author={Kainat Riaz and Muhammad Ahmed Mohsin and Ahsan Bilal and Muhammad Umer and Ayesha Mohsin and Aqib Riaz and Ali Subhan and John M. Cioffi},
      year={2026},
      eprint={2605.11328},
      archivePrefix={arXiv},
      primaryClass={cs.LG},
      url={https://arxiv.org/abs/2605.11328}, 
}

@misc{tinyzero,
author       = {Jiayi Pan and Junjie Zhang and Xingyao Wang and Lifan Yuan and Hao Peng and Alane Suhr},
title        = {TinyZero},
howpublished = {https://github.com/Jiayi-Pan/TinyZero},
note         = {Accessed: 2025-01-24},
year         = {2025}
}

@inproceedings{fttt,
    title = "Learning to Reason from Feedback at Test-Time",
    author = "Li, Yanyang  and
      Lyu, Michael R.  and
      Wang, Liwei",
    editor = "Che, Wanxiang  and
      Nabende, Joyce  and
      Shutova, Ekaterina  and
      Pilehvar, Mohammad Taher",
    booktitle = "Proceedings of the 63rd Annual Meeting of the {A}ssociation for {C}omputational {L}inguistics (Volume 1: Long Papers)",
    month = jul,
    year = "2025",
    address = "Vienna, Austria",
    publisher = "Association for Computational Linguistics",
    url = "https://aclanthology.org/2025.acl-long.262/",
    doi = "10.18653/v1/2025.acl-long.262",
    pages = "5241--5253",
    ISBN = "979-8-89176-251-0"
}
\bibliographystyle{iclr2027_conference}

\clearpage
\appendix
\section{Experiment setup}


\subsection{Data construction}
\label{sec:appendix:data}

We conduct experiments with two instruction-tuned models, Qwen3-4B-Instruct-2507~\citep{Yang2025Qwen3TR} and Llama-3.2-3B-Instruct~\citep{dubey2024llama}, on three domains: the Countdown arithmetic reasoning task, competition-level Math, and competitive Coding. Because we study problems that are hard for the base model, we build a model-specific hard set for each domain. We remove every problem that the base model already solves by naive sampling within our budget. For Math and Code problems, we remove problems solved within 1,024 attempts for Qwen3-4B-Instruct-2507 and 256 attempts for Llama3.2-3B-Instruct. For Countdown, we remove problems solved within 128 attempts by naive sampling from the base model for Qwen3-4B-Instruct-2507.

\paragraph{Attempt budget}
To keep the comparison fair, every method, including naive sampling, all baselines, and ours, gets the same budget of 4,096 attempts per problem for Math and Code problems and 256 attempts for Countdown problems.

\paragraph{Countdown.}
We only conduct Countdown experiments on Qwen3-4B-Instruct-2507 because Llama fails at most of problems for Countdown problems with four input numbers.
Each Countdown instance gives a set of integers and a target value. The model must write an arithmetic expression that uses each given integer exactly once, combined with the operations $+$, $-$, $\times$, and $\div$, and that evaluates exactly to the target. We verify a candidate by parsing its expression and evaluating it with exact rational arithmetic. 
We perform sampling on 120 problems in total from Tiny\_zero~\citep{tinyzero} and Count\_hard~\citep{countdown}.
Finally, we select 10 Countdown problems that the base model fails to solve within 128 attempts of naive sampling. Six come from the test split of Countdown\_hard~\citep{countdown}: five have six input numbers and one has eight. The other four come from the test splits of the five- and six-number TinyZero Countdown sets~\citep{tinyzero}: three have five input numbers and one has six.


\paragraph{Math.}
For Qwen3-4B-Instruct-2507, we sample 30 challenging problems from OlympiadBench~\citep{olympiad}. For Llama-3.2-3B-Instruct, we sample another 30 problems from AIME(24-26), HMMT\footnote{\url{https://www.hmmt.org}}, and OlympiadBench~\citep{olympiad}. 

\paragraph{Code.}
We sample 30 problems for Qwen3-4B-Instruct-2507 and 50 problems for Llama-3.2-3B-Instruct from the Codeforces problems in CodeContests~\citep{alphacode}. A generated program is counted as correct only if it passes all available test cases for the problem.




\subsection{Implementation Details}
\label{sec:appendix:implementation}
\paragraph{Objectives and baseline configurations}
Our method \methodname{} consists of SMO and KL as discussed in \S\ref{sec:method}. For the objective of SMO $-\log(1-p_\theta^\gamma)$, we adopt $\gamma = 0.5$ for all experiments. We use KL\_coefficient as $1.5$ for Qwen and $3.0$ for Llama. For NSR~\citep{nsr}, we following their setting to assign failed attempts reward $-1$. For SDPO, we follow \citet{sdpo} to minimize reverse KL to a stop-gradient, feedback-conditioned teacher with EMA momentum $0.99$. For all of tasks, we only apply wrong-answer verdict feedback to teacher to implement SDPO.

\paragraph{Adapter and optimization.}
For each problem, we initialize a fresh LoRA adapter~\citep{lora} and keep all pretrained weights frozen. We apply LoRA to the query, key, value, and output projections ($q/k/v/o$) of every attention layer, with rank $r=32$ and scaling factor $\alpha=64$. We optimize the adapter with AdamW, using a learning rate of $1\times10^{-4}$ and clipping the gradient norm at $1.0$.

\paragraph{Adaptation loop.}
Adaptation proceeds in iterations. At each iteration, we sample $k=8$ candidate solutions from the current adapted model and verify each one. If any candidate is correct, adaptation stops and the problem is marked as solved. Otherwise, all $k$ candidates have failed, and we take a single optimizer step on this batch of failed attempts. The loop repeats until a verified solution is found or the per-problem budget of 4,096 attempts is used up. With $k=8$, this budget allows at most 512 adaptation steps.

\paragraph{Decoding.}
We follow the recommended decoding setting for corresponding models, following ~\citet{doesrlvt}. Specifically, we use temperature of $T=0.6$, top-$p$ value of $0.95$, allowing a maximum generation of 16,384 tokens. We apply this setting to all baselines and our methods. Prompts are formatted with each model's chat template.

\section{Additional Results}
\label{sec:appendix}
\label{sec:appendix:add-result}

\subsection{Multi-Seed Robustness}
\label{app:multi_seed}

\begin{table}[h]
\centering
\small
\setlength{\tabcolsep}{4pt}
\begin{tabular}{c c c c}
\toprule
\textbf{PID} & \textbf{Naive Sampling Corr./$N$} & \textbf{\methodname{} (ours) \# Attempts} & \textbf{Avg. \# Attempts} \\
\midrule
2111 & 1/1128 &146, 116, 163    & 141.67 \\
2153 & 1/1206 & 100, 209, 173    & 160.67 \\
2255 & 0/4096 & 37, 53, 20    & 36.67 \\
2384 & 0/4096 & 166, 333, 152    & 217.00 \\
2919 & 2/2062 & 14, 340, 300     & 218.00 \\
\bottomrule
\end{tabular}
\caption{Multi-seed \methodname{} (ours) results on randomly selected math problems. Lower \# Attempts is better.}
\label{tab:replicated-cored}
\end{table}

\begin{table}[h]
\centering
\small
\setlength{\tabcolsep}{4pt}
\begin{tabular}{c c c c}
\toprule
\textbf{PID} & \textbf{Naive Sampling Corr./$N$} & \textbf{\methodname{} (ours) \# Attempts} & \textbf{Avg. \# Attempts} \\
\midrule
1515\_D & 7/9280  & 19, 191, 44, 228   & 120.50 \\
1796\_C & 1/8192  & 79, 569, 481, 642  & 442.75 \\
329\_A  & 11/8192 & 47, 10, 10, 15     & 20.50 \\
819\_C  & 1/8192  & 227, 460, 646, 11  & 336.00 \\

\bottomrule
\end{tabular}
\caption{Multi-seed \methodname{} (ours) results on randomly selected Codeforces problems. Lower \# Attempts is better.}
\label{tab:replicated-cored-code}
\end{table}

Our main experiments run each TTT method once per problem due to the substantial computational cost of per-problem TTT. To assess the robustness of the observed gains,  we randomly select subsets of math and coding problems and rerun \methodname{} with multiple random seeds on Qwen3-4B-Instruct, resetting the test-time adapter before each run. We do not repeat naive sampling experiments, since individual samples are drawn independently from the frozen model, whereas TTT trajectories are path-dependent through sequential parameter updates.

Tables~\ref{tab:replicated-cored} and~\ref{tab:replicated-cored-code} report multi-seed robustness. For each problem and seed, we reset the test-time adapter and rerun \methodname{} (ours) under the same failure-only protocol as in the main experiments. Each value in the \methodname{} (ours) \# Attempts column is one seed's first-success time $T^\star(x)$, and Avg. \# Attempts is the mean over the listed seeds. In Table~\ref{tab:replicated-cored-code}, Naive Sampling Corr./$N$ reports the number of correct solutions found by naive sampling from the frozen base model among $N$ rollouts.
Across different problems, \methodname{} finds a correct solution in every reported run with comparable number of attempts, suggesting that the observed improvements are not driven by a single favorable optimization trajectory.


\subsection{Additional Analysis}
\label{sec:appendix:additional-analysis}
\begin{figure}[!htbp]
\centering
\begin{minipage}[t]{0.48\linewidth}
    \vspace{0pt}
    \centering
    \includegraphics[width=\linewidth,height=0.70\linewidth,keepaspectratio]{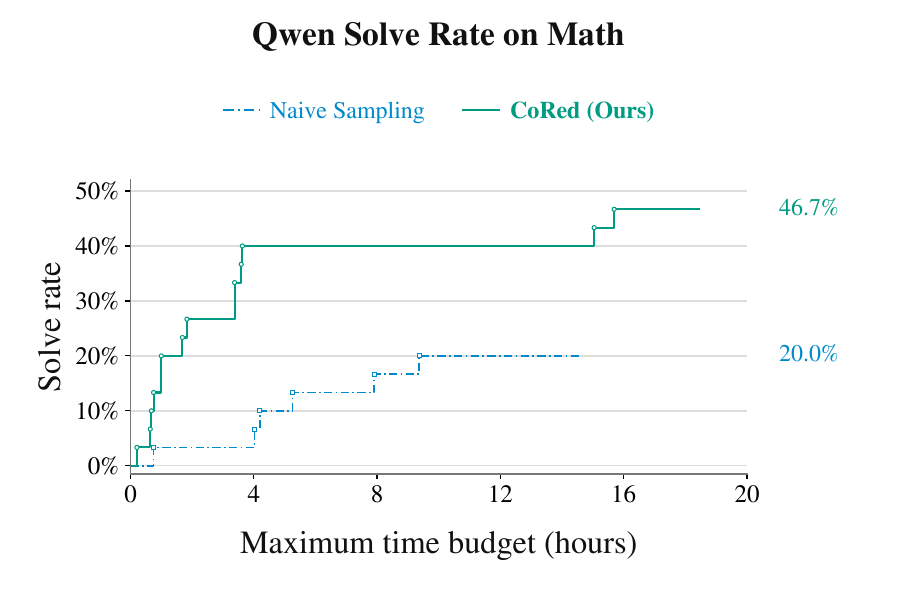}
    \caption{Solve rate on Qwen math problems versus estimated time, including sampling and gradient-update costs.}
    \label{fig:qwen-time}
\end{minipage}\hfill
\begin{minipage}[t]{0.48\linewidth}
    \vspace{0pt}
    \centering
    \includegraphics[width=\linewidth,height=0.70\linewidth,keepaspectratio]{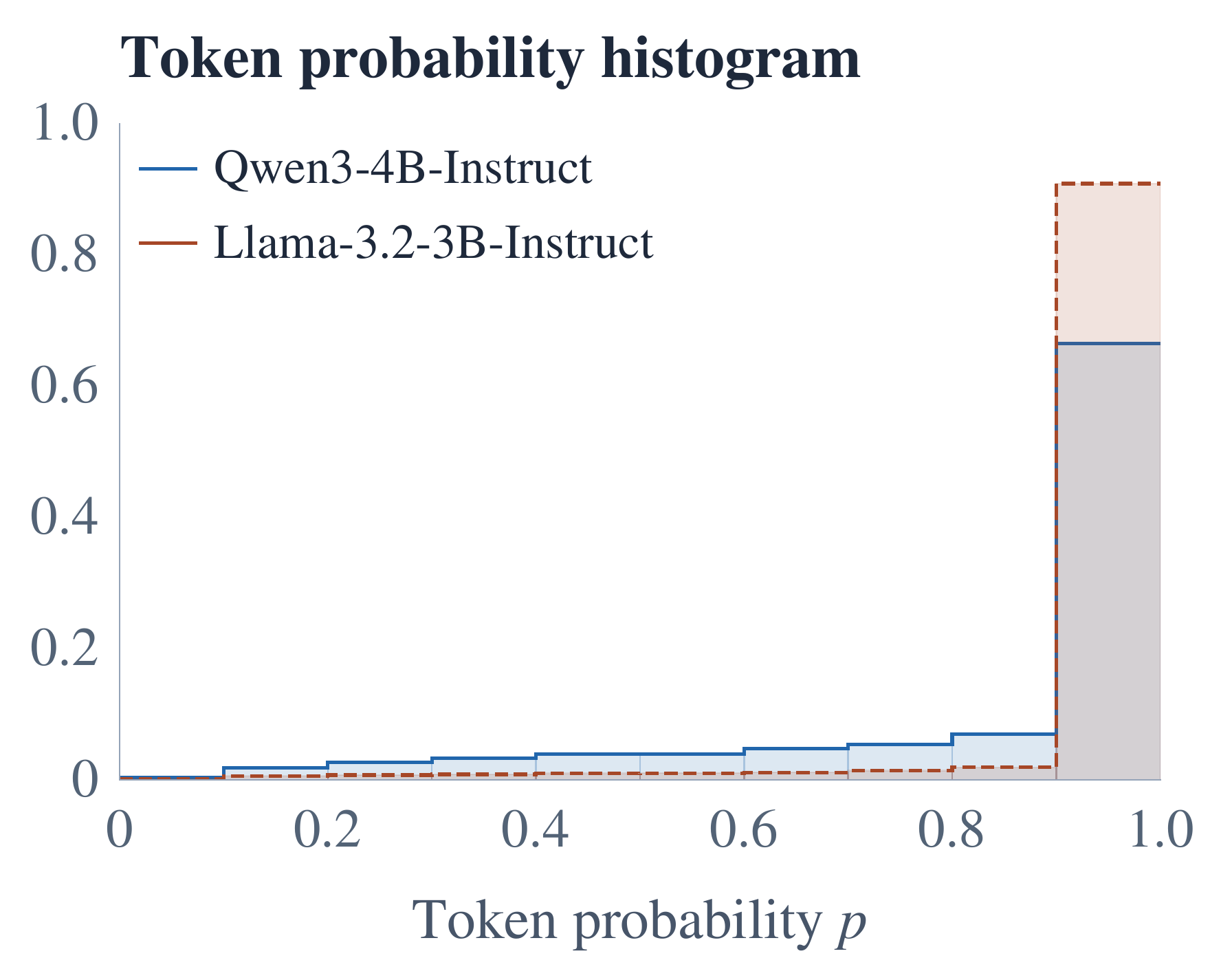}
    \caption{Sampled-token probability distributions. Llama assigns a larger fraction of tokens probabilities near one than Qwen.}
    \label{fig:token-prob-hist}
\end{minipage}
\end{figure}

\paragraph{Solve rate over estimated time.}
\label{appendix:estimated-time}
Figure~\ref{fig:qwen-time} complements the runtime analysis in \S\ref{sec:abalation}. Estimated time accounts for sampling and gradient updates using the mean latencies in Table~\ref{tab:ttt_latency}. Despite the update overhead, \methodname{} retains a substantial advantage over naive sampling: at eight hours per problem, it solves approximately 40\% of the Qwen math problems, compared with less than 20\% for naive sampling. Thus, the reduction in required attempts can translate into time savings.

\paragraph{Token probability histogram.}
\label{appendix:histogram}
Figure~\ref{fig:token-prob-hist} compares sampled-token probabilities for Qwen3-4B-Instruct and Llama-3.2-3B-Instruct. Llama's distribution is more concentrated near one, with roughly 90\% of tokens in the highest-probability bin. This motivates the token-gating discussion in \S\ref{sec:abalation}: when highly confident tokens dominate a trajectory, restricting negative updates to high-entropy positions may help focus adaptation on uncertain decisions.

\FloatBarrier

\subsection{Ablations on Llama}
\label{sec:appendix:llama-ablation}

\begin{figure}[!htbp]
    \centering
    \includegraphics[width=0.70\linewidth]{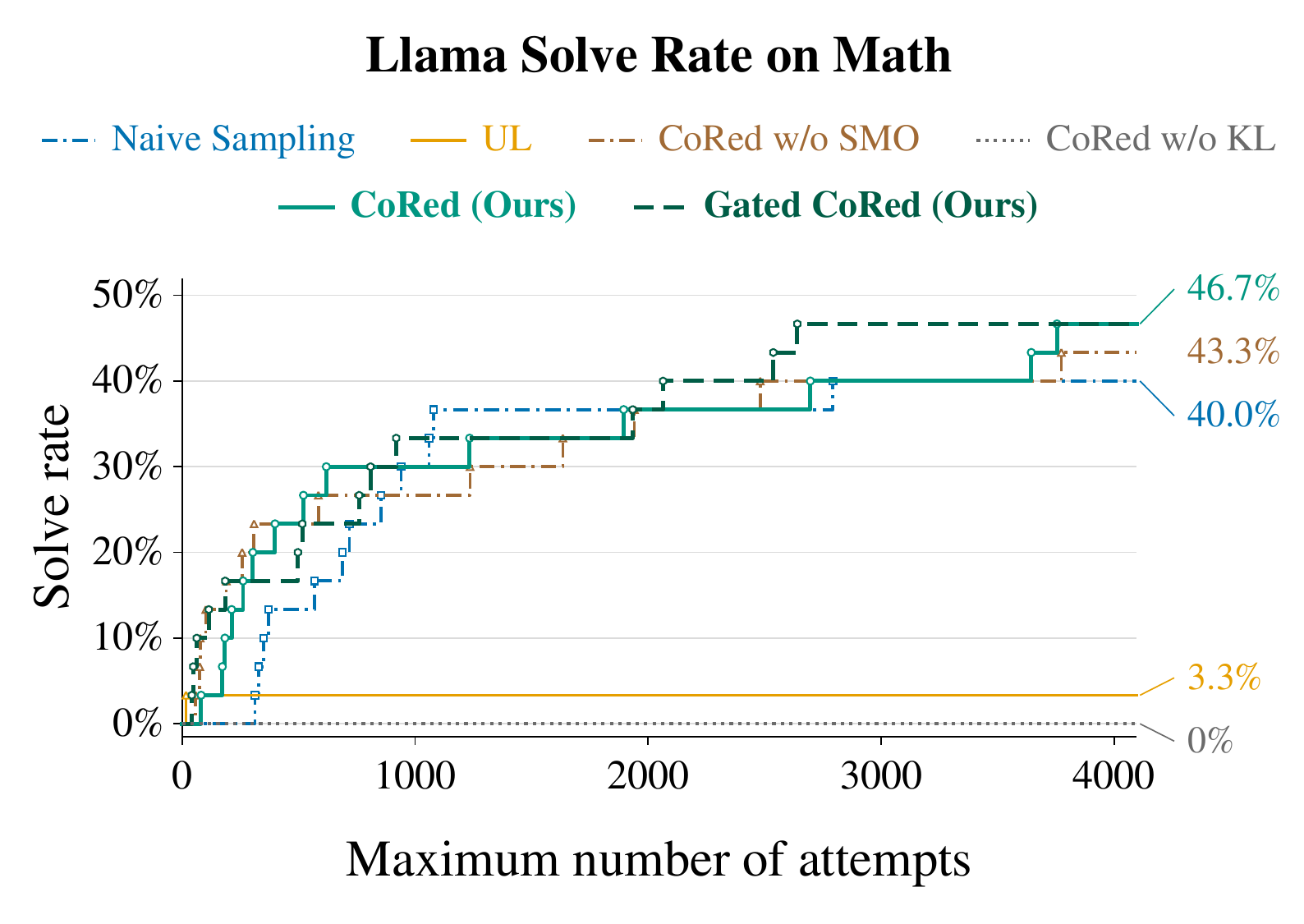}
    \caption{Math ablations on Llama-3.2-3B-Instruct. \methodname{} combines SMO with the base-policy KL constraint; Here we include the variants of \methodname{} w/o SMO and KL separately. The gated variant, naive sampling, and UL are included for comparison.}
    \label{fig:llama-math-all}
\end{figure}

Figure~\ref{fig:llama-math-all} reports the corresponding math ablations on Llama-3.2-3B-Instruct. We observe similar trends to Qwen: both SMO and the KL constraint contribute to performance, and removing the KL constraint causes the largest degradation.

\clearpage

\subsection{Gradient Effects of Negative Sample Reinforcement}
\label{sec:appendix-gradient-analysis}

We briefly examine NSR in the same manner as UL in \S\ref{sec:method}. Let $p=\operatorname{softmax}(z)$ denote the next-token distribution at a fixed prefix and $y$ the sampled token in a rejected trajectory. Following the token-level gradient analysis of \citet{nsr}, for the per-token loss $\ell_{\mathrm{NSR}}=p_y$ used in \S\ref{sec:failure-baselines}, the gradient is
\begin{equation}
\frac{\partial \ell_{\mathrm{NSR}}}{\partial z_y}
=p_y(1-p_y).
\end{equation}

Thus, NSR also suppresses the sampled logit, but its negative pressure is strongest at intermediate probabilities and vanishes at both extremes. Compared with UL, the additional factor $(1-p_y)$ reduces suppression of highly confident tokens. However, low-probability choices still receive weak updates, including potentially important reasoning branches. This may potentially contribute to NSR's weaker performance relative to \methodname{} in \S\ref{sec:exp}, as \methodname explicitly amplifies negative pressure on low-probability sampled tokens through SMO or gating.

\section{Baseline Comparisons and Length Analysis}


\subsection{Comparison with Additional Baselines}

To further study test-time training in our settings, we compare against two additional baselines: in-context retry and FTTT~\cite{fttt}. Due to compute limits during the rebuttal, we use Qwen3-4B-Instruct-2507 on 15 randomly sampled problems from Math (both baselines) and Llama3.2-3B-Instruct on 15 problems from Code (in-context retry only).

\paragraph{In-context retry.}
After each failed attempt, we append the most recent failed response to the prompt, followed by the message ``The answer is wrong. Try again.'' We then sample a new solution from the model. This repeats until the model produces a correct solution or runs out the budget.

\paragraph{FTTT.}
We follow the official implementation of FTTT~\cite{fttt} and evaluate both of its variants. Given a failed solution, FTTT w/ self-reflection trains the model to continue its own failed answer with ``Your answer is incorrect'', followed by a reflection generated by the base model. FTTT w/o self-reflection trains the model to predict only ``Your answer is incorrect'', with no self-generated feedback.

\paragraph{Results.}

Tables~\ref{tab:math_fttt_icl} and~\ref{tab:code_fttt_icl} report the number of problems solved (out of 15) under different budgets on Math and Code. Neither FTTT variant solves any problem in Math, where the base model fails with 1024 attempts (pass@1024~$=0$). This is consistent with the scope of FTTT: it was designed for problems with medium-difficulty with a budget of 32 attempts. In-context retry gives a small improvement over naive sampling on Code, solving one additional problem within a budget of 512, but it does not improve on Math. In contrast, CoRed solves 8/15 problems on Math and 5/15 on Code. Overall, both baselines fall well below CoRed on hard problems in both domains.

\begin{table}[t]
\centering

\begin{tabular}{lcccc}
\toprule
Math & 512 & 1024 & 2048 & 4096 \\
\midrule
Naive                & 1  & 1   & 1   & 3  \\
FTTT w/ Reflection   & 0    & 0 & 0 & 0 \\
FTTT w/o Reflection  & 0    & 0 & 0 & 0 \\
In-context Retry     & 1    & 1 & 1 & 1 \\
CoRed                & 2    & 4  & 5  & 8 \\
\bottomrule
\end{tabular}
\caption{Solved problems on Math (out of 15) for different methods, with different budgets}
\label{tab:math_fttt_icl}
\end{table}

\begin{table}[t]
\centering

\begin{tabular}{lcccc}
\toprule
Code & 512 & 1024 & 2048 & 4096 \\
\midrule
Naive                & 0    & 0  & 0  & 3  \\
In-context Retry     & 1    & 1 & 1 & 4 \\
CoRed                & 3    & 5  & 5  & 5  \\
\bottomrule
\end{tabular}
\caption{Solved problems on Code (out of 15) for different methods, with different budgets}
\label{tab:code_fttt_icl}
\end{table}

\subsection{Length Analysis}
We investigate the effect of TTT with CoRed on the length of responses, we consider our setting on Math with Qwen3-4B-Instruct-2507. 

\begin{table}[t]
  \centering

  \begin{tabular}{lrr}
    \toprule
    Generated tokens & Base sampling & CoRed \\
    \midrule
    Mean                     & 6,960   & 7,158   \\
    Median                   & 7,877   & 8,159   \\
    90th percentile          & 11,085  & 11,341  \\
    Hit 16,384-token limit   & 2.89\%  & 1.83\%  \\
    \bottomrule
  \end{tabular}
  \caption{Response length statistics (generated tokens per response), averaged over problems on Math with Qwen3-4B-Instruct.}
  \label{tab:response-length}
\end{table}

\begin{figure}[t]
  \centering
  \includegraphics[width=0.7\linewidth]{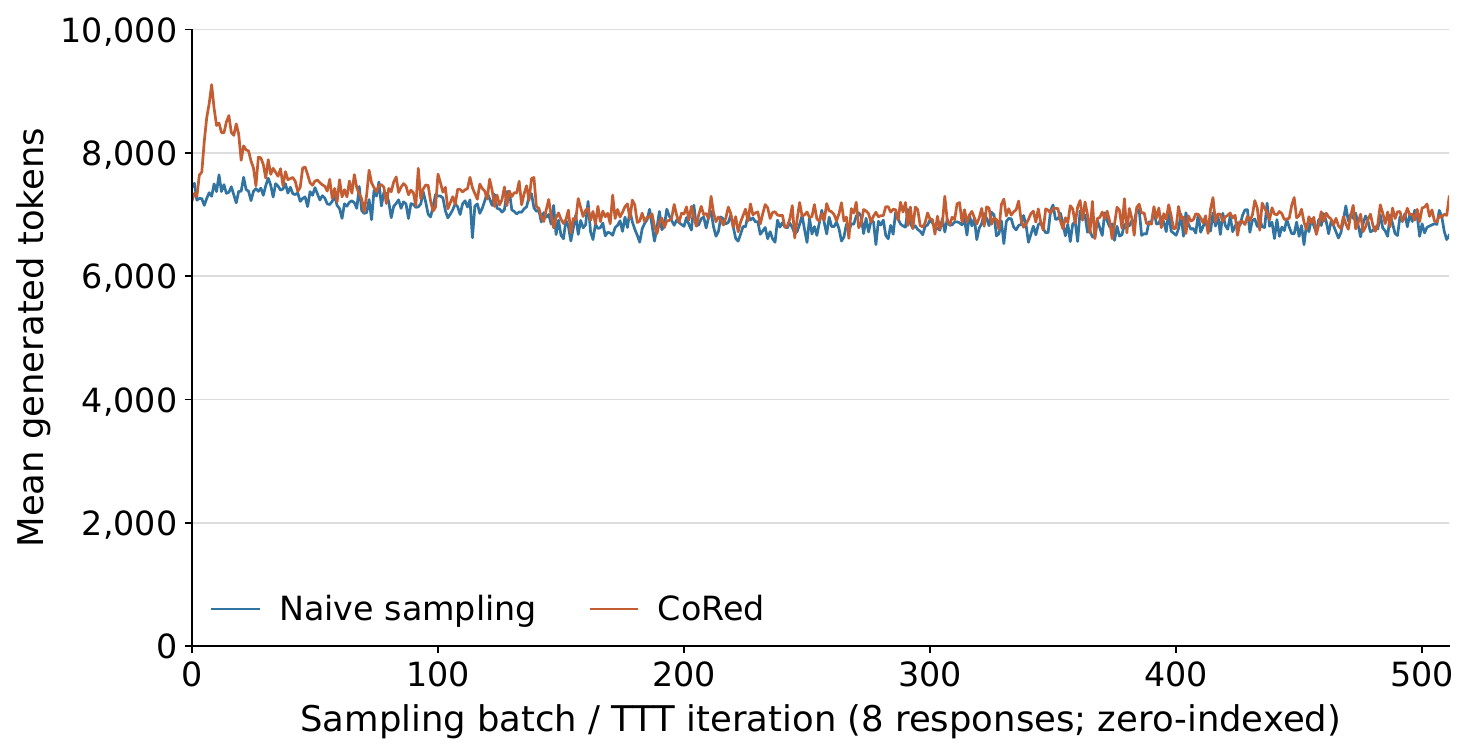}
  \caption{Mean response length over iterations on Math with Qwen3-4B-Instruct. The $x$-axis is the sampling batch for base sampling and the training iteration for CoRed (8 responses per batch; zero-indexed). The $y$-axis is the mean number of generated tokens per batch.}
  \label{fig:response-length-iteration}
\end{figure}

Table~\ref{tab:response-length} reports response length statistics for naive sampling and CoRed, and Figure~\ref{fig:response-length-iteration} plots the mean of generated tokens per response over TTT iterations. CoRed produces only modestly longer responses than naive sampling, and its length does not keep growing during training. After a brief rise in the first 10--20 iterations, the mean length settles and fluctuates stably at roughly the level of naive sampling. We attribute this to the KL anchor: it keeps sequence-level properties such as response length close to those of the base model, while the failure loss reshapes the token-level predictive distribution.

\paragraph{Length Maximization.}
To test whether a bias toward longer responses explains the solve-rate gains, we add a length-maximization baseline. In each batch, we perform SFT on the longest of the 8 sampled responses, regardless of correctness, using the same base-policy KL term as CoRed. For efficiency, we run it with Qwen3-4B-Instruct-2507 on the 15 random problems from Math.

\begin{figure}[t]
  \centering
  \includegraphics[width=\linewidth]{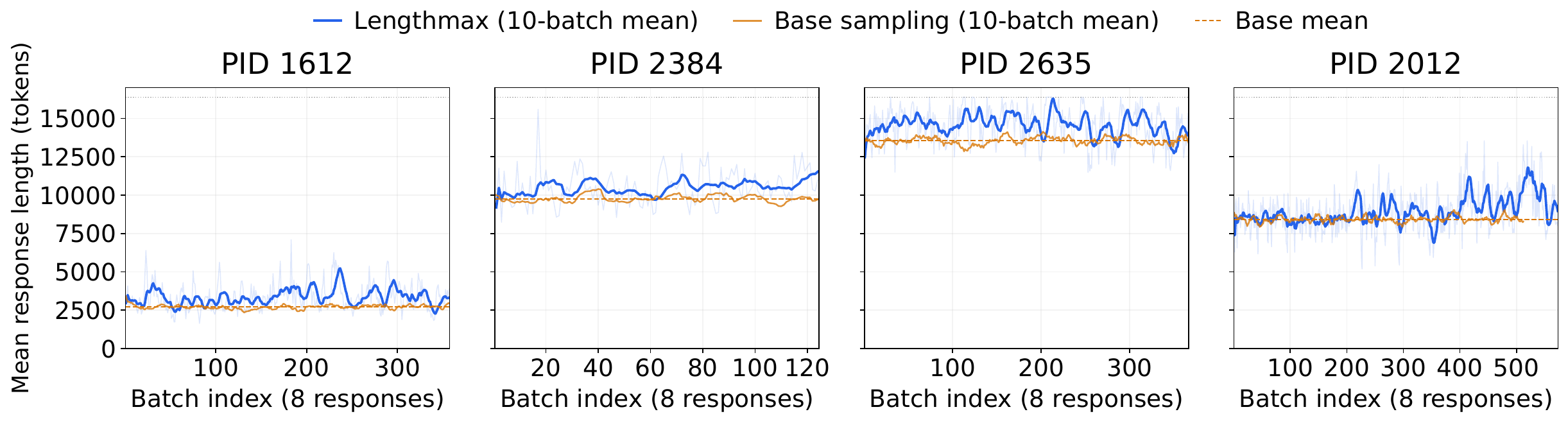}
  \caption{Mean response length over the training for Qwen on four problems from Math.}
  \label{fig:response-length-sample}
\end{figure}

Table~\ref{tab:solved} reports the results. Length maximization solves 4/15 problems, one more than naive sampling (3/15) and well below CoRed (8/15). Figure~\ref{fig:response-length-sample} shows the mean response length over training on four problems. The response length rises early and then fluctuates consistently at a level above naive sampling, without bringing any improvement in performance.

\begin{table}[t]
\centering

\begin{tabular}{lc}
\toprule
Method & Solved / Total \\
\midrule
Naive sampling      & 3 / 15 \\
Length-maximization & 4 / 15 \\
CoRed               & \textbf{8 / 15} \\
\bottomrule
\end{tabular}
\caption{Comparison of CoRed with a Length maximization baseline on 15 randomly sampled Math question.}
\label{tab:solved}
\end{table}

\end{document}